\documentclass[twoside]{IEEEtran}
\usepackage{amsmath,amsfonts}
\usepackage[ruled,vlined,commentsnumbered,linesnumbered]{algorithm2e}
\SetKwInput{KwIn}{Input}
\SetKwInput{KwParam}{Params}
\SetKwInput{KwOut}{Output}
\SetKw{Continue}{continue}
\DontPrintSemicolon
\usepackage{array}
\usepackage[caption=false,font=normalsize,labelfont=sf,textfont=sf]{subfig}
\usepackage{textcomp}
\usepackage{stfloats}
\usepackage{url}
\usepackage{multirow}
\usepackage{verbatim}
\usepackage{graphicx}
\usepackage{cite}
\usepackage{hyperref}
\usepackage{xcolor}
\usepackage{booktabs}
\usepackage{float}
\usepackage{threeparttable}
\hypersetup{colorlinks=true,
linkcolor=black,
anchorcolor=red,
citecolor=blue,
filecolor=red,
urlcolor=black,
pdfauthor=author}
\usepackage{tikz}
\definecolor{lime}{HTML}{A6CE39}
\DeclareRobustCommand{\orcidicon}{
	\begin{tikzpicture}
	\draw[lime, fill=lime] (0,0) 
	circle [radius=0.16] 
	node[white] {{\fontfamily{qag}\selectfont \tiny ID}};	\draw[white, fill=white] (-0.0625,0.095) 
	circle [radius=0.007];	\end{tikzpicture}
	\hspace{-2mm}}
\foreach \x in {A, ..., Z}{
	\expandafter\xdef\csname orcid\x\endcsname{\noexpand\href{https://orcid.org/\csname orcidauthor\x\endcsname}{\noexpand\orcidicon}}
	}

\begin{document}

\title{GVF: XYT 3D Gaussian Video Field for Generic Video Representation and Real-Time Rendering} 

\author{Xuyang Tang\!\!\orcidA{}, \textit{Graduate Student Member}, \textit{IEEE}, Keyu Chen\!\!\orcidB{}, and Yuxiang Sun\!\!\orcidC{}, \textit{Senior Member}, \textit{IEEE}
\thanks{
This work was supported in part by Hong Kong Research Grants Council under Grant 21217625, and in part by City University of Hong Kong under Grant 9610675. \textit{(Corresponding author: Yuxiang Sun.)}
}
\thanks{Xuyang Tang is with the Department of Mechanical Engineering, The Hong Kong Polytechnic University, Hung Hom, Kowloon, Hong Kong.}
\thanks{Keyu Chen and Yuxiang Sun are with the Department of Mechanical Engineering, City University of Hong Kong, Tat Chee Avenue, Kowloon, Hong Kong (e-mail: yx.sun@cityu.edu.hk).}
}

\IEEEaftertitletext{\vspace{-1.0\baselineskip}}
\maketitle

\begin{abstract}
Accurate and efficient video representations with fine-grained details and high perceptual quality is essential for recent emerging video applications, such as large foundation model-based video understanding and generation. However, conventional video coding techniques rely on carefully designed handcrafted descriptors, while implicit neural representations for videos suffer from blurring, artifacts, slow rendering, and prohibitive training costs. To address these issues, we propose the XYT 3D Gaussian video field (GVF), a pioneering paradigm of generic video representation using continuous XYT 3D Gaussian fields. We formulate not only a temporally sliced rasterization process with improved tile-based intersection algorithm, but also a slab-based rasterization process in a fully 3D intersection and rendering manner for video synthesis with XYT 3D Gaussians. The forward propagation and backward gradients of both rasterization processes are analytically derived and efficiently implemented in CUDA kernels. In addition, we introduce a sliding-chunk training strategy and a spatiotemporal Gaussian densification strategy to accelerate training and capture fine details. Extensive experiments on both artificial and real captured films demonstrate the superior performance of GVF in terms of video synthesis quality, rendering speed, training efficiency, and memory consumption.
\end{abstract}


\section{Introduction}

\IEEEPARstart{M}{odeling} video signals from image sequences and synthesizing high-definition videos in real time have long been fundamental research topics in computer vision and graphics \cite{guo2025survey}. Conventional video coding techniques rely on meticulously hand-crafted standards to address redundancies in pixel-wise storage \cite{schwarz2007overview,sullivan2012overview,bross2021overview} and establish the basis of modern multimedia and streaming signals. However, with the evolution of artificial intelligence (AI)-based videos and text-to-video foundation models, the demand for video customization, understanding, and generation presents significant challenges to achieving accurate and efficient video representations that support feature embedding and enable high-fidelity synthesis.

The success of deep learning has motivated the development of learning-based video codecs. Neural networks have been used to replace conventional coding modules \cite{rippel2019learned, mentzer2022vct}, while end-to-end neural coding frameworks \cite{lu2019dvc} and jointly optimized encoder-decoder architectures \cite{hu2021fvc} further improve rate-distortion performance. However, neural model architectures have become increasingly intricate, and the resulting rise in computational complexity by several orders of magnitude has impeded their widespread deployment.

Meanwhile, implicit neural representations (INRs) model videos as continuous spatiotemporal fields using multilayer perceptrons (MLPs) \cite{sitzmann2020implicit} or convolutional neural networks (CNNs) \cite{chen2021nerv}. Later works incorporate positional encoding \cite{mildenhall2021nerf}, spatial context \cite{li2022nerv}, optical flow \cite{lee2023ffnerv}, and feature grids \cite{chen2023hnerv, yan2024ds} to improve reconstruction quality and temporal consistency. Although INR-based methods alleviate computational complexity to some extent, the training cost and decoding speed remain unsatisfactory. Moreover, they rely on fully decoding the implicit representation to render arbitrary frames, which is unfavorable for streaming media.

Recently, 3D Gaussian splatting (3DGS) \cite{kerbl20233d} has achieved high-fidelity rendering through differentiable rasterization. Explicit modeling of radiance fields with 3D Gaussians enables efficient rendering, editing, segmentation \cite{he2026survey}, and style transfer \cite{zhang2025stylizedgs} for static scene reconstruction \cite{tang2026dronesplat+}. Subsequent studies lift 3DGS into 4D space to represent dynamic scenes and render videos from given viewpoints by modeling Gaussian motion \cite{luiten2024dynamic}, introducing spatiotemporal deformation fields \cite{wu20244d}, or coupling spatial and temporal dimensions through 4D Gaussians \cite{yang2024real, duan20244d}. Other works further explore Gaussian videos using either 3D Gaussians in canonical space \cite{sun2024splatter, liu2025exploration} or dynamic 2D Gaussians on the image plane \cite{wang2025gsvc,liu2025d2gv,smolak2025vegas}.

However, video representations based on dynamic scenes typically rely on accurate pose and depth priors, whereas most streaming videos lack multi-view captures. Moreover, artificial videos, such as animations and special-effects films, do not possess physical intrinsic/extrinsic parameters or geometric priors and are often filled with discontinuous montage edits and frequent shot transitions, making motion and deformation estimation meaningless. Current research struggles to address these limitations. Therefore, exploring more generic representations suitable for arbitrary streaming videos is crucial for tasks such as stylized video and AI-driven video generation.

\begin{figure*}[t]
\setlength{\abovecaptionskip}{0pt} 
\setlength{\belowcaptionskip}{0pt} 
\centering
\includegraphics[width=0.85\linewidth]{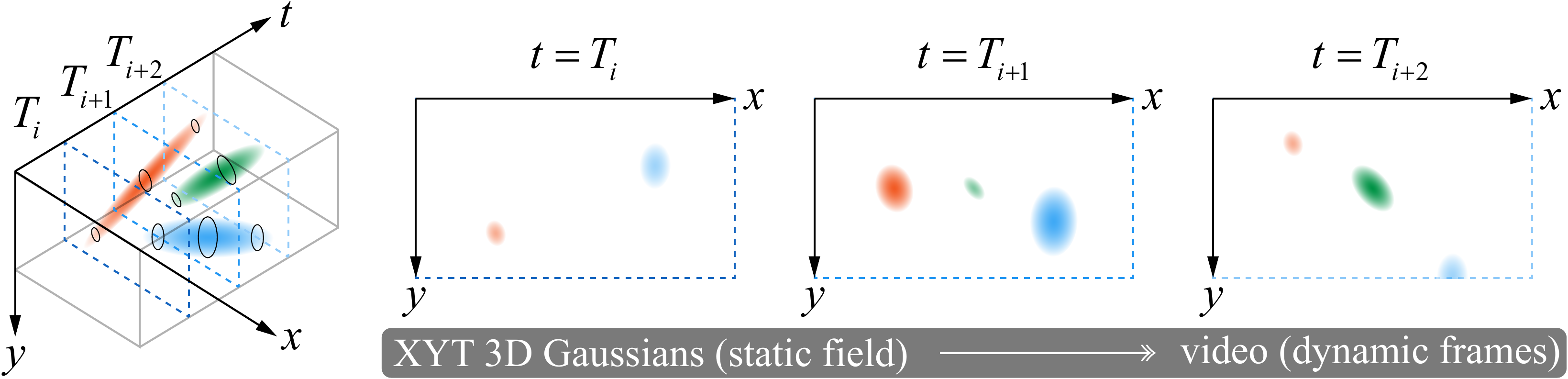}
\caption{A novel video representation that maps the XYT 3D Gaussian spatiotemporal field to dynamic video frames. The 2D Gaussian distribution of color in a frame is the conditional distribution of the 3D Gaussian at a given time. The mean, scale, and rotation of the XYT 3D Gaussians reflect motion, orientation, deformation, emergence, and vanishing in the 2D slices.}
\label{fig:xyt_3dgs_representation}
\end{figure*}

To address the aforementioned challenges, we propose the XYT 3D Gaussian video field (GVF), a novel generic video representation defined by spatiotemporal 3D Gaussian primitives in the XYT domain, where XYT denotes the two spatial (X, Y) and one temporal (T) dimensions. As illustrated in Fig. \ref{fig:xyt_3dgs_representation}, the video is modeled as a spatiotemporal continuous field, assuming that video content follows a Gaussian distribution over time and maintains correlations with spatial distributions. It constitutes a continuous Gaussian field regression that enables the reconstruction of arbitrary videos, including artificial and real captured films, without requiring camera intrinsic/extrinsic parameters or prior knowledge.

Different from the original rasterization process of 3DGS based on projection transformation and ray accumulation with depth sorting, we formulate two rasterization processes for efficient video synthesis tailored to the characteristics of XYT 3D Gaussians: (1) tile-based rasterization with temporal slicing, which reduces the dimensionality of 3D Gaussians into 2D Gaussians and synthesizes frames through weighted blending on the image plane, integrated with a tile-based 2D parallel computation scheme; and (2) slab-based rasterization, which synthesizes a video clip directly from the 3D Gaussian field, integrated with a slab-based 3D parallel computation scheme. For both processes, we analytically derive the forward computations and backward gradients, and implement efficient parallel execution within CUDA kernels. To enhance computational efficiency, we propose Gaussian-tile and Gaussian-slab intersection algorithms from geometric perspectives, together with a sliding-chunk training strategy based on the chunk-split GVF model. To capture appearance and motion variations, we propose a spatiotemporal Gaussian densification strategy. Furthermore, we conduct extensive experiments on public datasets and demonstrate that GVF outperforms the state-of-the-art (SOTA) methods, achieving high-fidelity real-time video rendering while significantly reducing both training time and GPU memory consumption. Our code is open-sourced.\footnote{Our code is available at \url{https://github.com/lab-sun/GVF}} The main contributions of this work are summarized as follows:

\begin{enumerate}
\item We propose a pioneering paradigm of video representation using continuous XYT 3D Gaussian fields, which conceptualizes video as a mapping from a high-dimensional static Gaussian field to low-dimensional dynamic frames, providing a more generic and intrinsic modeling of videos.
\item We present a temporally sliced rasterization process for GVF, along with an improved tile-based Gaussian-weighted blending method for video synthesis.
\item We introduce a novel slab-based rasterization process for GVF, enabling direct rasterization within the 3D Gaussian video field in a fully 3D parallel manner, which inherently accommodates batched training and inference.
\item We provide analytic derivations of forward propagation and backward gradients for both two rasterization processes, which are implemented in CUDA kernels in parallel.
\item We present the Gaussian-tile and Gaussian-slab intersection algorithms from geometric perspectives and design a sliding-chunk training strategy to prevent computational redundancy. We establish a spatiotemporal Gaussian densification strategy to enhance fine-grained textures.
\item We conduct extensive experiments on challenging public datasets, demonstrating the superior performance of our paradigm in rendering quality, along with remarkable training and rendering acceleration and efficient GPU memory usage.
\end{enumerate}

The remainder of this paper is organized as follows. Section \uppercase\expandafter{\romannumeral2} reviews related work from the perspective of different representations. Section \uppercase\expandafter{\romannumeral3} presents the details of the proposed method. Section \uppercase\expandafter{\romannumeral4} discusses the experimental results of the comparative and ablation studies. Conclusions and future work are drawn in the last section.

\section{Related Work}

Conventional video codecs, such as H.264/AVC \cite{schwarz2007overview}, H.265/HEVC \cite{sullivan2012overview}, and H.266/VVC \cite{bross2021overview}, have been extensively studied for standardized video. However, they are limited in supporting semantic understanding, content manipulation, and cross-modal integration (e.g., text, images, and audio). This necessitates the exploration of novel video representations tailored to video foundation models and AI-driven video creation. Accordingly, this section reviews recent advances in differentiable optimization-based video representations categorized by method type and highlights the key research gaps.

\subsection{Learning-based Video Representation}

Learning-based video coding is regarded as an extension of conventional methods, in which neural networks are integrated into the conventional pipeline to enhance performance. DVC \cite{lu2019dvc} pioneered end-to-end joint optimization with autoencoder-style architectures. Building upon this framework, subsequent works improve coding efficiency through advanced motion prediction, including scale-space optical flow \cite{agustsson2020scale}, recurrent models \cite{yang2020learning}, and conditional entropy modeling \cite{liu2020conditional}. FVC \cite{hu2021fvc} and DCVC \cite{li2021deep} further shift from residual coding to conditional feature-domain coding for richer context modeling. Follow-up variants, such as DCVC-TCM \cite{sheng2022temporal} and DCVC-DC \cite{li2023neural}, incorporate feature propagation, spatiotemporal entropy models, and diverse contextual priors to boost performance. Additionally, transformer-based architectures \cite{mentzer2022vct} have been explored to map frames into latent representations. Despite achieving performance comparable to the latest standards, learning-based video codecs continue to encounter inherent challenges. The increased computational complexity of feature-extraction models reduces efficiency and hinders real-time decoding of high-definition video.

\subsection{INR-based Video Representation}

Besides typical end-to-end models, INR-based video representations map video content into implicit spaces. Early INRs \cite{sitzmann2020implicit, rho2022neural} learn pixel-wise representations from spatiotemporal coordinates to color values. NeRV \cite{chen2021nerv} introduces frame-wise representations for faster decoding, while E-NeRV \cite{li2022nerv} decomposes features into spatial and temporal contexts. CNeRV \cite{chen2022cnerv} and DNeRV \cite{zhao2023dnerv} enhance adaptability and motion modeling through content-adaptive embeddings and dynamic features. FFNeRV \cite{lee2023ffnerv} incorporates optical flow to enforce temporal consistency, whereas DS-NeRV \cite{yan2024ds} decomposes videos into static and dynamic components. Further research has investigated patch-wise representations \cite{bai2023ps,kwan2023hinerv,maiya2023nirvana} to enable longer sequences and higher-resolution video. Recent methods employ hybrid representations, with HNeRV \cite{chen2023hnerv, zhang2024boosting} utilizing content-adaptive embeddings and evenly distributed parameters, while T-NeRV \cite{saethre2024combining} combines frame-specific and group of pictures (GOP)-specific features. CoDeF \cite{ouyang2024codef} employs a multi-resolution 2D/3D hash grid based on a content canonical field and a temporal deformation field. Despite advances in implicit representations, existing methods still struggle with unsatisfactory performance on casually captured videos, fail to meet real-time rendering requirements, and incur prohibitive training costs. Crucially, implicit storage cannot be decomposed, which makes streaming transmission infeasible.

\subsection{Gaussian Splatting-based Video Representation}

3DGS \cite{kerbl20233d} has recently emerged as a new paradigm for static 3D scene reconstruction, offering high-fidelity novel view synthesis and real-time rendering. In the domain of video synthesis, one research branch is based on dynamic scenes, where the original 3DGS is extended to dynamic 3D scene reconstruction, enabling video representations that support arbitrary viewpoint rendering. Luiten et al. propose dynamic 3D Gaussians \cite{luiten2024dynamic} to track the translation and rotation of each Gaussian primitive over time in a manner consistent with physical properties, while subsequent works introduce spatiotemporal deformation fields \cite{wu20244d, lu20243d, yang2024deformable, jin2026design} and trajectory-based motion representations \cite{kratimenos2024dynmf}. Recent studies further formulate spatiotemporal 4D Gaussian primitives \cite{yang2024real}, including 4D-rotor Gaussian splatting \cite{duan20244d} and temporal Gaussian hierarchy \cite{xu2024representing, wang2026video4dgen}, to model dynamic scenes and render long videos. Another branch focuses on video representations without reconstructing physical 3D worlds or requiring camera poses. VGR \cite{sun2024splatter}, GaussianVideo \cite{bond2025gaussianvideo}, and related approaches \cite{liu2025exploration} represent videos using dynamic 3DGS in canonical space, whereas VeGaS \cite{smolak2025vegas}, GSVC \cite{wang2025gsvc}, and D2GV \cite{liu2025d2gv} explore motion and deformation modeling based on 2D Gaussian primitives for dynamic frames \cite{waczynska2025mirage,zhang2024gaussianimage}.

Existing Gaussian splatting-based video representations still face several limitations. First, video synthesis based on 4D dynamic scenes requires dense multi-view observations, whereas most captured videos provide only sparse or single-view inputs, making reliable dynamic scene reconstruction infeasible. Second, modeling the motion and deformation of 3D or 2D Gaussian primitives remains challenging under large motions, severe deformations, and content appearance or disappearance. Third, existing methods often rely on camera poses, depth, optical flow, or semantic priors, which are difficult to obtain for casually captured videos and are often invalid in artificial content such as computer graphics (CG) films, animations, and screen recordings. Consequently, they fall short of serving as a generic video representation. Finally, despite real-time rendering efficiency, the hour-level training cost and memory consumption remain substantial.

\section{The Proposed Method}
In this section, we first revisit the modeling and rasterization process of the original 3DGS to provide a clear distinction. Then, we present in detail the formulation of GVF, together with the tile-based and slab-based rasterization processes, the derivation of backward gradients, the intersection algorithms, and the adopted sliding-chunk and densification strategies.

\subsection{Preliminaries}
3DGS models static scenes using a set of anisotropic three-dimensional Gaussian primitives, which are described as:
\begin{equation}
\mathcal{G}=\left\{\mathcal{G}_{i}:(\mu, s, q, o, S H)\right\}_{i=1}^{N},\label{eq:xyz_3d_gaussian_definition}
\end{equation}
where $N$ denotes the number of Gaussians in the scene model. The mean $\mu \in \mathbb{R}^{3}$ specifies the position, the scale $s \in \mathbb{R}^{3}$ and the quaternion $q \in \mathbb{R}^{4}$ represent the shape and rotation of the Gaussians. The appearance is defined by the opacity $o \in \mathbb{R}$ and view-dependent spherical harmonics (SH) coefficients $S H \in \mathbb{R}^{k}$ ($k$ is related to the SH order).

The 3D covariance matrix $\boldsymbol{\Sigma} \in \mathbb{R}^{3 \times 3}$ of the Gaussian is expressed in terms of the scale matrix $\mathbf{S} \in \mathbb{R}^{3 \times 3}$ and the rotation matrix $\mathbf{R} \in \text{SO}(3)$ to ensure a valid positive semi-definite covariance matrix:
\begin{equation}
\boldsymbol{\Sigma}=\mathbf{R S S}^{\top} \mathbf{R}^{\top},
\label{eq:3d_covariance}
\end{equation}
where $\top$ denotes the matrix transpose. $\mathbf{S}=\operatorname{diag}(s)$, and $\mathbf{R}$ is obtained from a unit quaternion $q$ with real part $q_{r}$ and imaginary parts $q_{i}, q_{j}, q_{k}$ via Eq.~\eqref{eq:rotation}:
\begin{equation}\small
\mathbf{R}=2\begin{bmatrix}
\frac{1}{2}-\left(q_{j}^{2}+q_{k}^{2}\right) & \left(q_{i} q_{j}-q_{r} q_{k}\right) & \left(q_{i} q_{k}+q_{r} q_{j}\right)\\
\left(q_{i} q_{j}+q_{r} q_{k}\right) & \frac{1}{2}-\left(q_{i}^{2}+q_{k}^{2}\right) & \left(q_{j} q_{k}-q_{r} q_{i}\right) \\
\left(q_{i} q_{k}-q_{r} q_{j}\right) & \left(q_{j} q_{k}+q_{r} q_{i}\right) & \frac{1}{2}-\left(q_{i}^{2}+q_{j}^{2}\right)
\end{bmatrix}.\label{eq:rotation}
\end{equation}

Subsequently, each primitive is formulated as a Gaussian distribution:
\begin{equation}
\mathcal{G}(\mathbf{x})=e^{-\frac{1}{2}(\mathbf{x}-\mu)^{\top} \boldsymbol{\Sigma}^{-1}(\mathbf{x}-\mu)},
\label{eq:3d_gaussian_distribution}
\end{equation}
where $\mathbf{x}=[x, y, z]^{\top} \in \mathbb{R}^{3}$ denotes an arbitrary position in the 3D scene.

For a given view, the 3D Gaussian is projected onto the image plane and transformed into a 2D Gaussian. The projection of the 3D Gaussian is divided into two processes: the projection of the 3D mean $\mu$ and the projection of the 3D covariance $\boldsymbol{\Sigma}$. The rendering camera under a specific view is described by its intrinsic matrix $\mathbf{K} \in \mathbb{R}^{3 \times 3}$ and extrinsic matrix $\mathbf{T}_{\mathrm{cw}} \in \text{SE}(3)$:
\begin{equation}
\mathbf{K}=\begin{bmatrix}
f_{x} & 0 & c_{x}\\
0 & f_{y} & c_{y} \\
0 & 0 & 1
\end{bmatrix}, \ 
\mathbf{T}_{\mathrm{cw}}=\begin{bmatrix}
R_{\mathrm{cw}} & t_{\mathrm{cw}} \\
0 & 1
\end{bmatrix},
\label{eq:intrinsic_and_extrinsic}
\end{equation}
where $f_{x}, f_{y}$ are the focal lengths, and $c_{x}, c_{y}$ are the principal point coordinates of the camera plane. $R_{\mathrm{cw}} \in \text{SO}(3)$ and $t_{\mathrm{cw}} \in \mathbb{R}^{3}$ denote the rotation and translation of the camera pose.

The 3D mean $\mu$ of the Gaussian is first converted into homogeneous coordinates and then transformed into the position $\mathbf{t}=\left[t_{x}, t_{y}, t_{z}, 1\right]^{\top} \in \mathbb{R}^{4}$ in the camera coordinate system by the extrinsic matrix $\mathbf{T}_{\mathrm{cw}}$. It is subsequently transformed into the position $\mathbf{t}^{\prime}=\left[t_{x}^{\prime}, t_{y}^{\prime}, t_{z}^{\prime}, t_{w}^{\prime}\right]^{\top} \in \mathbb{R}^{4}$ in normalized clip space using the projection matrix $\mathbf{P} \in \mathbb{R}^{4 \times 4}$, as follows:
\begin{equation}
\mathbf{t}=\mathbf{T}_{\mathrm{cw}}
\begin{bmatrix}
\mu & 1
\end{bmatrix}^{\top}, \ 
\mathbf{t}^{\prime}=\mathbf{P} \mathbf{t},
\label{eq:position_in_camera_space_and_normalized_clip_space}
\end{equation}
where $\mathbf{P}$ is defined as:
\begin{equation}
\mathbf{P}=\begin{bmatrix}
\frac{2 f_{x}}{\mathrm{W}} & 0 & 0 & 0\\
0 & \frac{2 f_{y}}{\mathrm{H}} & 0 & 0 \\
0 & 0 & \frac{f+n}{f-n} & -\frac{2 f n}{f-n}  \\
0 & 0 & 1 & 0
\end{bmatrix},
\label{eq:projection_matrix}
\end{equation}
where $\mathrm{W}$ and $\mathrm{H}$ denote the output image width and height, while $n$ and $f$ represent the near and far clipping planes. Finally, the 2D mean $\mu_{2 \mathrm{D}} \in \mathbb{R}^{2}$ of the projected Gaussian in pixel coordinates is obtained as:
\begin{equation}
\mu_{2 \mathrm{D}}=\begin{bmatrix}
\left(\mathrm{W} \cdot t_{x}^{\prime} / t_{w}^{\prime}+1\right) / 2+c_{x}\\
\left(\mathrm{H} \cdot t_{y}^{\prime} / t_{w}^{\prime}+1\right) / 2+c_{y}
\end{bmatrix}.
\label{eq:projected_2d_mean}
\end{equation}

\begin{figure*}[t]
\setlength{\abovecaptionskip}{0pt} 
\setlength{\belowcaptionskip}{0pt} 
\centering
\includegraphics[width=0.95\linewidth]{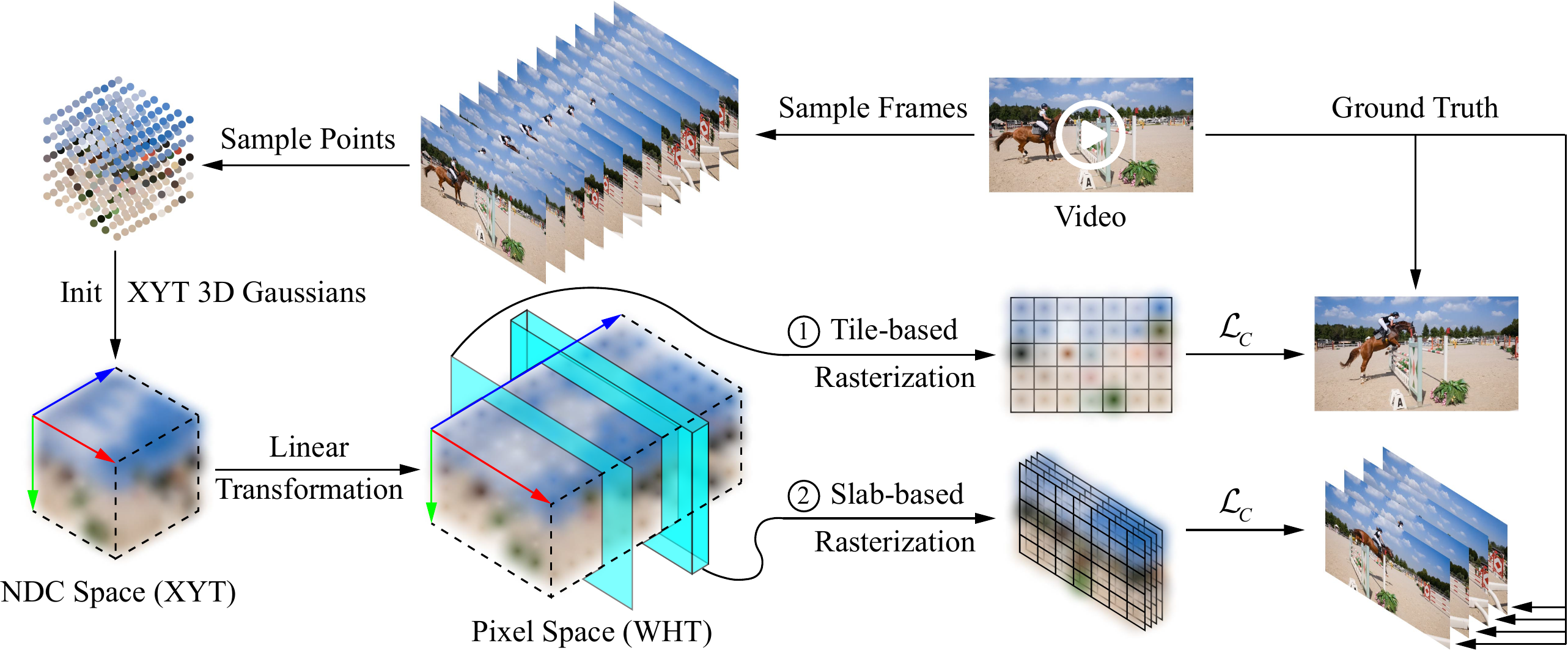}
\caption{The overview of GVF. Given an arbitrary video, a point cloud with spatiotemporal coordinates $(x, y, t)$ and initial 3D covariances is sampled from the frame sequence to initialize XYT 3D Gaussians in the normalized device coordinate (NDC) space. Through a linear transformation, the XYT 3D Gaussians are transformed into pixel space at the actual video scale. Using either tile-based or slab-based rasterization, video frames at a specified time or over a temporal clip can be rendered. The entire rendering pipeline is fully differentiable, allowing the color loss between the rendered frames and the video to be backpropagated to the parameters of the XYT 3D Gaussians, thereby optimizing the Gaussian video field.}
\label{fig:pipeline}
\end{figure*}

The 3D covariance $\boldsymbol{\Sigma}$ of the Gaussian is first transformed into the camera coordinate system by the camera rotation $R_{\mathrm{cw}}$. Since perspective projection is nonlinear, the projection function is linearized at the mean using a first-order Jacobian approximation, and the 3D covariance $\boldsymbol{\Sigma}$ is affinely transformed into the 2D covariance $\boldsymbol{\Sigma}_{2 \mathrm{D}} \in \mathbb{R}^{2 \times 2}$ in the pixel coordinate system, as given by:
\begin{equation}
\boldsymbol{\Sigma}_{2 \mathrm{D}}=J R_{\mathrm{cw}} \boldsymbol{\Sigma} R_{\mathrm{cw}}^{\top} J^{\top},\label{eq:projected_2d_covariance}
\end{equation}
where the Jacobian matrix $J \in \mathbb{R}^{2 \times 3}$ is defined as:
\begin{equation}
J=\begin{bmatrix}
f_{x} / t_{z} & 0 & -f_{x} \cdot t_{x} / t_{z}^{2}\\
0 & f_{y} / t_{z} & -f_{y} \cdot t_{y} / t_{z}^{2}
\end{bmatrix}.
\label{eq:jacobian_matrix}
\end{equation}

Thus, each projected Gaussian is formulated as a 2D Gaussian distribution:
\begin{equation}
\mathcal{G}_{2 \mathrm{D}}\left(\mathbf{x}_{2 \mathrm{D}}\right)=e^{-\frac{1}{2}\left(\mathbf{x}_{2 \mathrm{D}}-\mu_{2 \mathrm{D}}\right)^{\top} \boldsymbol{\Sigma}_{2 \mathrm{D}}^{-1}\left(\mathbf{x}_{2 \mathrm{D}}-\mu_{2 \mathrm{D}}\right)},
\label{eq:projected_2d_gaussian_distribution}
\end{equation}
where $\mathbf{x}_{2 \mathrm{D}}=[x, y]^{\top} \in \mathbb{R}^{2}$ denotes the pixel coordinates in the image.

Then, the entire image is partitioned into tiles of $16 \times 16$ pixels. For each projected 2D Gaussian, an axis-aligned bounding box is derived from the $99 \%$ confidence ellipse ($3 \sigma$ range) using the largest eigenvalue of the 2D covariance. Based on the extent of the bounding box, Gaussian-tile pairs are associated, and the projected Gaussians are sorted by depth for each tile. 

Finally, each pixel color $\mathcal{C}_{p} \in \mathbb{R}^{3}$ is accumulated by compositing the Gaussians along the viewing ray in front-to-back depth order, as given by:
\begin{equation}
\mathcal{C}_{p}=\sum_{i \in N} c_{i} \alpha_{i} \prod_{j=1}^{i-1}\left(1-\alpha_{j}\right),
\label{eq:color_alpha_blending}
\end{equation}
where $c=SH\left(\left(\mu-t_{cw}\right) /\left\|\mu-t_{cw}\right\|\right) \in \mathbb{R}^{3}$ denotes the color of a Gaussian, which is computed from the view direction using spherical harmonic coefficients, and $\alpha=o \cdot \mathcal{G}_{2 \mathrm{D}} \in \mathbb{R}$ represents the opacity distribution.

The backpropagation process is essentially the inverse of the aforementioned rasterization process. The pixel color loss is propagated back to the parameters in Eq.~\eqref{eq:xyz_3d_gaussian_definition} with standard chain rule mechanics. Detailed gradients and derivations can be found in \cite{ye2025gsplat}.

\subsection{Tile-based GVF}

The three dimensions of XYT 3D Gaussians correspond to the two spatial dimensions $x, y$ together with the temporal dimension $t$. Different from 3DGS, which models a static scene, GVF essentially represents a continuous spatiotemporal video field $\mathcal{V}(x, y, t) \in \mathbb{R}^{3}$. Specifically, GVF models a video using a set of anisotropic three-dimensional Gaussian primitives, described as follows:
\begin{equation}
\mathcal{G}=\left\{\mathcal{G}_{i}:(\mu, s, q, c)\right\}_{i=1}^{N},
\label{eq:xyt_3d_gaussian_definition}
\end{equation}
where $N$ denotes the number of Gaussians. For Gaussian ellipsoids in a 3D video field, the mean $\mu \in \mathbb{R}^{3}$ specifies the spatiotemporal position, while the scale $s \in \mathbb{R}^{3}$ corresponds to the lengths of the three axes, and the quaternion $q \in \mathbb{R}^{4}$ represents the rotation of the Gaussians. Since the pixel colors in an image are already the result of fully accumulated light, opacity is unnecessary because the underlying light transport process is ignored. In addition, as the view direction is no longer relevant, spherical harmonics are replaced directly with the color $c \in \mathbb{R}^{3}$. This representation adopts a simplified modeling, with each Gaussian defined by 13 parameters.

Fig.~\ref{fig:pipeline} illustrates the detailed pipeline of GVF. The input to the framework is a set of temporal RGB image frames $\mathbf{F}$ extracted from an arbitrary video:
\begin{equation}
\mathbf{F}=\left\{\mathcal{C}_{t} \mid \mathcal{C} \in \mathbb{R}^{\mathrm{H} \times \mathrm{W} \times 3}\right\}_{t=0}^{\mathrm{T}},\label{eq:frames_set}
\end{equation}
where $\mathrm{W}, \mathrm{H}, \mathrm{T}$ denote the width, height, and duration of the video, respectively. $\mathcal{C}_{t}$ represents the color image at time $t$. We uniformly sample a point cloud from the video frames at intervals of $\Delta w, \Delta h, \Delta t$, and transform it into the $[0,1]^{3}$ NDC space to initialize the mean $\mu^{\prime} \in \mathbb{R}^{3}$ as:
\begin{equation}
\mu^{\prime}=\begin{bmatrix}
\frac{w \cdot \Delta w}{\mathrm{W}} & \frac{h \cdot \Delta h}{\mathrm{H}} & \frac{t \cdot \Delta t}{\mathrm{T}}
\end{bmatrix}^{\top},\label{eq:3d_mean_in_ndc_space}
\end{equation}
where $w, h, t$ are sampling indices along the width, height, and time dimensions, respectively, as follows:
\begin{equation}\small
w=0, \ldots,\left\lfloor\frac{\mathrm{W}}{\Delta w}\right\rfloor;\
h=0, \ldots,\left\lfloor\frac{\mathrm{H}}{\Delta h}\right\rfloor;\
t=0, \ldots,\left\lfloor\frac{\mathrm{T}}{\Delta t}\right\rfloor,
\label{eq:sampling_indices}
\end{equation}
where $\left\lfloor\cdot\right\rfloor$ denotes the floor function.

Similarly, the scale $s^{\prime} \in \mathbb{R}^{3}$ is initialized in the NDC space to be half of the sampling interval:
\begin{equation}
s^{\prime}=\begin{bmatrix}
\frac{\Delta w}{2 \mathrm{W}} & \frac{\Delta h}{2 \mathrm{H}} & \frac{\Delta t}{2 \mathrm{T}}
\end{bmatrix}^{\top}.
\label{eq:scale_in_ndc_space}
\end{equation}

The quaternion $q \in \mathbb{R}^{4}$ is initialized as the identity rotation. The initial color $c$ is assigned based on the positional indices.

\noindent\textbf{Rasterization.} In the NDC space, the 3D covariance $\boldsymbol{\Sigma}^{\prime} \in \mathbb{R}^{3 \times 3}$ of XYT 3D Gaussians can be constructed from the scale $s^{\prime}$ and the quaternion $q$ according to Eq.~\eqref{eq:3d_covariance} and Eq.~\eqref{eq:rotation}. Consequently, the primitive is expressed as a 3D Gaussian distribution $\mathcal{G}^{\prime}\left(\mathbf{x}^{\prime}\right)$:
\begin{equation}
\mathcal{G}^{\prime}\left(\mathbf{x}^{\prime}\right)=e^{-\frac{1}{2}\left(\mathbf{x}^{\prime}-\mu^{\prime}\right)^{\top} \boldsymbol{\Sigma}^{\prime-1}\left(\mathbf{x}^{\prime}-\mu^{\prime}\right)},
\label{eq:xyt_3d_gaussian_in_ndc_space}
\end{equation}
where $\mathbf{x}^{\prime}=\left[x^{\prime}, y^{\prime}, t^{\prime}\right]^{\top} \in \mathbb{R}^{3}$ denotes a spatiotemporal position in the NDC space. The Gaussian $\mathcal{G}^{\prime}\left(\mathbf{x}^{\prime}\right)$ is first transformed into the pixel space as $\mathcal{G}(\mathbf{x})$, where its mean $\mu \in \mathbb{R}^{3}$ and covariance $\boldsymbol{\Sigma} \in \mathbb{R}^{3 \times 3}$ are derived via the linear transformation given by:
\begin{equation}
\begin{aligned}
& \mu=\mathbf{L} \mu^{\prime}, \boldsymbol{\Sigma}=\mathbf{L} \boldsymbol{\Sigma}^{\prime} \mathbf{L}^{\top},  \\
& \mathcal{G}(\mathbf{x})=e^{-\frac{1}{2}(\mathbf{x}-\mu)^{\top} \boldsymbol{\Sigma}^{-1}(\mathbf{x}-\mu)},
\label{eq:3d_mean_3d_covariance_xyt_3d_gaussian_in_pixel_space}
\end{aligned}
\end{equation}
where $\mathbf{L}=\operatorname{diag}(\mathrm{W}, \mathrm{H}, \mathrm{T}) \in \mathbb{R}^{3 \times 3}$ represents the transformation matrix, and $\mathbf{x}=[x, y, t]^{\top} \in \mathbb{R}^{3}$ denotes the spatiotemporal position in the actual-scale video field. The mean $\mu$ and covariance $\boldsymbol{\Sigma}$ can be defined as:
\begin{equation}
\mu=\begin{bmatrix}
\mu_{1}\\
\mu_{2} \\
\mu_{3}
\end{bmatrix},\ 
\boldsymbol{\Sigma}=\begin{bmatrix}
\Sigma_{11} & \Sigma_{12} & \Sigma_{13} \\
\Sigma_{21} & \Sigma_{22} & \Sigma_{23} \\
\Sigma_{31} & \Sigma_{32} & \Sigma_{33}
\end{bmatrix}.\label{eq:3d_mean_and_3d_covariance}
\end{equation}

The linear transformation from the NDC space enables the rendering of video frames at arbitrary resolutions besides the training resolution, including super-resolution, without retraining.

For the tile-based rasterization, one frame is rendered at a time. Different from 3DGS, planar Gaussians are obtained through dimensionality reduction by temporal slicing rather than by projection transformation from the viewing perspective. Given a fixed time $t$, the XYT 3D Gaussian $\mathcal{G}(\mathbf{x})$ can be reduced to a 1D marginal distribution over time $\mathcal{G}_{\mathrm{1D}}(t)$ and a 2D conditional distribution over the spatial domain $\mathcal{G}_{2 \mathrm{D}}(x, y \mid t)$, both of which are Gaussian distributions, as follows:
\begin{equation}
\mathcal{G}(\mathbf{x})=\mathcal{G}_{1 \mathrm{D}}(t) \cdot \mathcal{G}_{2 \mathrm{D}}(x, y \mid t).\label{eq:3d_gaussian_by_1d_marginal_distribution_and_2d_conditional_distribution}
\end{equation}

Thus, the 1D mean $\mu_{\mathrm{1D}} \in \mathbb{R}$ and variance $\boldsymbol{\Sigma}_{\mathrm{1D}} \in \mathbb{R}$ are derived as:
\begin{equation}
\mu_{1 \mathrm{D}}=\mu_{3}, \
\boldsymbol{\Sigma}_{1 \mathrm{D}}=\Sigma_{33},
\label{eq:1d_mean_and_1d_variance}
\end{equation}
and the 2D mean $\mu_{2 \mathrm{D}} \in \mathbb{R}^{2}$ and covariance $\boldsymbol{\Sigma}_{2 \mathrm{D}} \in \mathbb{R}^{2 \times 2}$ are derived as:
\begin{equation}
\begin{aligned}
& \mu_{2 \mathrm{D}}=\mu_{12}+\Sigma_{12,3} \Sigma_{33}^{-1}\left(t-\mu_{3}\right),\\
& \boldsymbol{\Sigma}_{2 \mathrm{D}}=\Sigma_{12,12}-\Sigma_{12,3} \Sigma_{33}^{-1} \Sigma_{3,12},
\label{eq:2d_mean_and_2d_covariance}
\end{aligned}
\end{equation}
where $\mu_{12}$, $\Sigma_{12,12}$, $\Sigma_{12,3}$, and $\Sigma_{3,12}$ are obtained from:
\begin{equation}
\begin{aligned}
& \mu_{12}=\begin{bmatrix}
\mu_{1} \\
\mu_{2}
\end{bmatrix},\ 
\Sigma_{12,12}=\begin{bmatrix}
\Sigma_{11} & \Sigma_{12} \\
\Sigma_{21} & \Sigma_{22}
\end{bmatrix},  \\
& \Sigma_{12,3}=\begin{bmatrix}
\Sigma_{13} \\
\Sigma_{23}
\end{bmatrix},\ 
\Sigma_{3,12}=\begin{bmatrix}
\Sigma_{31} & \Sigma_{32}
\end{bmatrix}.\label{eq:components_of_mean_and_covariance}
\end{aligned}
\end{equation}

Consequently, the 1D marginal distribution $\mathcal{G}_{\mathrm{1D}}(t)$ and the 2D conditional distribution $\mathcal{G}_{2 \mathrm{D}}\left(\mathbf{x}_{2 \mathrm{D}}\right)$ are respectively defined as follows:
\begin{equation}
\begin{aligned}
& \mathcal{G}_{1 \mathrm{D}}(t)=e^{-\frac{\left(t-\mu_{1 \mathrm{D}}\right)^{2}}{2 \boldsymbol{\Sigma}_{1 \mathrm{D}}}},\\
& \mathcal{G}_{2 \mathrm{D}}\left(\mathbf{x}_{2 \mathrm{D}}\right)=e^{-\frac{1}{2}\left(\mathbf{x}_{2 \mathrm{D}}-\mu_{2 \mathrm{D}}\right)^{\top} \boldsymbol{\Sigma}_{2 \mathrm{D}}^{-1}\left(\mathbf{x}_{2 \mathrm{D}}-\mu_{2 \mathrm{D}}\right)},
\label{eq:1d_marginal_distribution_and_2d_conditional_distribution}
\end{aligned}
\end{equation}
where $\mathbf{x}_{2 \mathrm{D}}=[x, y]^{\top} \in \mathbb{R}^{2}$ denotes the pixel coordinates in the image.

Since the sliced Gaussians lie in the same image plane, depth sorting is not required. By partitioning the image plane into tiles, intersections between 2D Gaussians and tiles are detected based on the $3 \sigma$ range, and the Gaussian-tile pairs are assigned. As the color contributions of the 2D Gaussians associated with each pixel are order-independent, the ray-attenuation-based color accumulation in Eq.~\eqref{eq:color_alpha_blending} is not adopted. Instead, we employ weighted $\alpha$-blending to synthesize the expected color of each pixel $\mathcal{C}_{p}^{exp} \in \mathbb{R}^{3}$:
\begin{equation}\small
\mathcal{C}_{p}^{exp }=\mathcal{C}_{p}^{acc} / \mathcal{O}_{p}^{acc}=\sum_{i \in N} c_{i} \alpha_{i} / \sum_{i \in N} \alpha_{i}, \alpha_{i}=\mathcal{G}_{i, 1 \mathrm{D}} \cdot \mathcal{G}_{i, 2 \mathrm{D}},\label{eq:expected_color_blending_of_tile}
\end{equation}
where $\mathcal{C}_{p}^{acc} \in \mathbb{R}^{3}$ and $\mathcal{O}_{p}^{acc} \in \mathbb{R}$ denote the accumulated color and alpha, respectively, while $N$ represents the number of associated 2D Gaussians contributing to the queried pixel. 

As a result, the loss $\mathcal{L}_{C} \in \mathbb{R}$ between the rendered color image $\mathcal{C}^{exp} \in \mathbb{R}^{\mathrm{H} \times \mathrm{W} \times 3}$ and the video frame $\mathcal{C}$ is computed and backpropagated to optimize the XYT 3D Gaussian parameters:
\begin{equation}
\mathcal{L}_{C}=\left\|\mathcal{C}^{exp}-\mathcal{C}\right\|_{1}.\label{eq:loss}
\end{equation}

\noindent\textbf{Gradients.} The derivation of the gradients is the reverse process of forward propagation and follows the chain rule of differentiation. In the following, we denote $\partial x:=\frac{\partial \mathcal{L}}{\partial x}$, i.e., the gradient of the loss with respect to the variable $x$. Given the loss gradients with respect to the accumulated color $\partial \mathcal{C}_{p}^{acc} \in \mathbb{R}^{3}$ and the accumulated alpha $\partial \mathcal{O}_{p}^{acc} \in \mathbb{R}$ of each pixel computed by automatic differentiation, the color gradient $\partial c \in \mathbb{R}^{3}$ and the alpha gradient $\partial \alpha \in \mathbb{R}$ are obtained as follows:
\begin{equation}
\begin{aligned}
& \partial c=\alpha \partial \mathcal{C}_{p}^{acc},\\
& \partial \alpha=c \partial \mathcal{C}_{p}^{acc}+\partial \mathcal{O}_{p}^{acc}.
\label{eq:color_gradient_and_alpha_gradient}
\end{aligned}
\end{equation}

We have $\alpha=\mathcal{G}_{\mathrm{1D}} \cdot \mathcal{G}_{2 \mathrm{D}}$. Letting $\mathcal{G}_{\mathrm{1D}}=e^{-\sigma_{\mathrm{1D}}}$ and $\mathcal{G}_{2 \mathrm{D}}=e^{-\sigma_{2 \mathrm{D}}}$, the gradients $\partial \sigma_{\mathrm{1D}} \in \mathbb{R}$ and $\partial \sigma_{2 \mathrm{D}} \in \mathbb{R}$ are computed as:
\begin{equation}
\partial \sigma_{1 \mathrm{D}}=\partial \sigma_{2 \mathrm{D}}=-e^{-\sigma_{1 \mathrm{D}}} e^{-\sigma_{2 \mathrm{D}}} \partial \alpha.\label{eq:1d_sigma_gradient_and_2d_sigma_gradient}
\end{equation}

From $\partial \sigma_{\mathrm{1D}}$, let $\left(t-\mu_{\mathrm{1D}}\right)=\Delta_{\mathrm{1D}}$. The gradients $\partial \Delta_{\mathrm{1D}} \in \mathbb{R}$ and $\partial \boldsymbol{\Sigma}_{\mathrm{1D}}^{-1} \in \mathbb{R}$ are derived as:
\begin{equation}
\begin{aligned}
& \partial \Delta_{1 \mathrm{D}}=\boldsymbol{\Sigma}_{1 \mathrm{D}}^{-1} \Delta_{1 \mathrm{D}} \partial \sigma_{1 \mathrm{D}},  \\
& \partial \boldsymbol{\Sigma}_{1 \mathrm{D}}^{-1}=\frac{1}{2} \Delta_{1 \mathrm{D}}^{2} \partial \sigma_{1 \mathrm{D}}.\label{eq:1d_delta_gradient_and_1d_variance_inverse_gradient}
\end{aligned}
\end{equation}

Thus, the gradients of the 1D mean $\partial \mu_{\mathrm{1D}} \in \mathbb{R}$ and the 1D variance $\partial \boldsymbol{\Sigma}_{\mathrm{1D}} \in \mathbb{R}$ are derived as:
\begin{equation}
\begin{aligned}
& \partial \mu_{1 \mathrm{D}}=-\partial \Delta_{1 \mathrm{D}},  \\
& \partial \boldsymbol{\Sigma}_{1 \mathrm{D}}=-\boldsymbol{\Sigma}_{1 \mathrm{D}}^{-2} \partial \boldsymbol{\Sigma}_{1 \mathrm{D}}^{-1}.
\label{eq:1d_mean_gradient_and_1d_variance_gradient}
\end{aligned}
\end{equation}

From $\partial \sigma_{2 \mathrm{D}}$, let $\left(\mathbf{x}_{2 \mathrm{D}}-\mu_{2 \mathrm{D}}\right)=\Delta_{2 \mathrm{D}}$. The gradients $\partial \Delta_{2 \mathrm{D}} \in \mathbb{R}^{2}$ and $\partial \boldsymbol{\Sigma}_{2 \mathrm{D}}^{-1} \in \mathbb{R}^{2 \times 2}$ are derived as:
\begin{equation}
\begin{aligned}
& \partial \Delta_{2 \mathrm{D}}=\boldsymbol{\Sigma}_{2 \mathrm{D}}^{-1} \Delta_{2 \mathrm{D}} \partial \sigma_{2 \mathrm{D}},  \\
& \partial \boldsymbol{\Sigma}_{2 \mathrm{D}}^{-1}=\frac{1}{2} \Delta_{2 \mathrm{D}} \Delta_{2 \mathrm{D}}^{\top} \partial \sigma_{2 \mathrm{D}}.\label{eq:2d_delta_gradient_and_2d_covariance_inverse_gradient}
\end{aligned}
\end{equation}

Thus, the gradients of the 2D mean $\partial \mu_{2 \mathrm{D}} \in \mathbb{R}^{2}$ and the 2D covariance $\partial \boldsymbol{\Sigma}_{2 \mathrm{D}} \in \mathbb{R}^{2 \times 2}$ are derived as:
\begin{equation}
\begin{aligned}
& \partial \mu_{2 \mathrm{D}}=-\partial \Delta_{2 \mathrm{D}},  \\
& \partial \boldsymbol{\Sigma}_{2 \mathrm{D}}=-\boldsymbol{\Sigma}_{2 \mathrm{D}}^{-1} \partial \boldsymbol{\Sigma}_{2 \mathrm{D}}^{-1} \boldsymbol{\Sigma}_{2 \mathrm{D}}^{-1}.\label{eq:2d_mean_gradient_and_2d_covariance_gradient}
\end{aligned}
\end{equation}

Referring to Eq.~\eqref{eq:1d_mean_and_1d_variance} and Eq.~\eqref{eq:2d_mean_and_2d_covariance}, for $\partial \mu_{3} \in \mathbb{R}$, we have:
\begin{equation}
\frac{\partial \mu_{1 \mathrm{D}}}{\partial \mu_{3}}=1,\ 
\frac{\partial \mu_{2 \mathrm{D}}}{\partial \mu_{3}}=-\Sigma_{12,3} \Sigma_{33}^{-1}.\label{eq:derivations_to_mean3}
\end{equation}

Thus, $\partial \mu_{3}$ is derived as:
\begin{equation}
\partial \mu_{3}=\partial \mu_{1 \mathrm{D}}-\Sigma_{33}^{-1} \Sigma_{12,3}^{\top} \partial \mu_{2 \mathrm{D}}.\label{eq:mean3_gradient}
\end{equation}

For $\partial \Sigma_{33} \in \mathbb{R}$, we have:
\begin{equation}
\begin{aligned}
& \frac{\partial \boldsymbol{\Sigma}_{1 \mathrm{D}}}{\partial \Sigma_{33}}=1,\ 
\frac{\partial \mu_{2 \mathrm{D}}}{\partial \Sigma_{33}}=-\Sigma_{12,3} \Sigma_{33}^{-2}\left(t-\mu_{3}\right),\\
& \frac{\partial \boldsymbol{\Sigma}_{2 \mathrm{D}}}{\partial \Sigma_{33}}=\Sigma_{12,3} \Sigma_{33}^{-2} \Sigma_{3,12}.
\label{eq:derivations_to_3d_covariance33}
\end{aligned}
\end{equation}

Thus, $\partial \Sigma_{33}$ is derived as:
\begin{equation}
\begin{aligned}
\partial \Sigma_{33} & =\partial \boldsymbol{\Sigma}_{1 \mathrm{D}}-\left(t-\mu_{3}\right) \Sigma_{33}^{-2} \Sigma_{12,3}^{\top} \partial \mu_{2 \mathrm{D}}  \\
& +\Sigma_{33}^{-2} \Sigma_{12,3}^{\top} \partial \boldsymbol{\Sigma}_{2 \mathrm{D}} \Sigma_{3,12}^{\top}.\label{eq:3d_covariance33_gradient}
\end{aligned}
\end{equation}

In addition, $\partial \mu_{12} \in \mathbb{R}^{2}$ and $\partial \Sigma_{12,12} \in \mathbb{R}^{2 \times 2}$ are derived as:
\begin{equation}
\partial \mu_{12}=\partial \mu_{2 \mathrm{D}}, \
\partial \Sigma_{12,12}=\partial \boldsymbol{\Sigma}_{2 \mathrm{D}}.\label{eq:mean12_gradient_and_covariance12_12_gradient}
\end{equation}

For $\partial \Sigma_{12,3} \in \mathbb{R}^{2}$, we have:
\begin{equation}
\begin{aligned}
& \frac{\partial \mu_{2 \mathrm{D}}}{\partial \Sigma_{12,3}}=\Sigma_{33}^{-1}\left(t-\mu_{3}\right),  \\
& \frac{\partial \boldsymbol{\Sigma}_{2 \mathrm{D}}}{\partial \Sigma_{12,3}}=-\Sigma_{33}^{-1} \Sigma_{3,12}.\label{eq:derivations_to_covariance12_3}
\end{aligned}
\end{equation}

Thus, $\partial \Sigma_{12,3}$ is derived as:
\begin{equation}
\partial \Sigma_{12,3}=\Sigma_{33}^{-1}\left(t-\mu_{3}\right) \partial \mu_{2 \mathrm{D}}-\Sigma_{33}^{-1} \partial \boldsymbol{\Sigma}_{2 \mathrm{D}} \Sigma_{3,12}^{\top}.\label{eq:covariance12_3_gradient}
\end{equation}

For $\partial \Sigma_{3,12} \in \mathbb{R}^{2}$, we have:
\begin{equation}
\frac{\partial \boldsymbol{\Sigma}_{2 \mathrm{D}}}{\partial \Sigma_{3,12}}=-\Sigma_{12,3} \Sigma_{33}^{-1}.\label{eq:derivation_to_covariance3_12}
\end{equation}

Thus, $\partial \Sigma_{3,12}$ is derived as:
\begin{equation}
\partial \Sigma_{3,12}=-\Sigma_{33}^{-1} \Sigma_{12,3}^{\top} \partial \boldsymbol{\Sigma}_{2 \mathrm{D}}.\label{eq:covariance3_12_gradient}
\end{equation}

Due to the symmetry of the covariance matrix, the gradients need to be merged as:
\begin{equation}
\begin{aligned}
& \partial \Sigma_{12,3}=\partial \Sigma_{12,3}+\partial \Sigma_{3,12}^{\top}  \\
& =\Sigma_{33}^{-1}\left(t-\mu_{3}\right) \partial \mu_{2 \mathrm{D}}-\Sigma_{33}^{-1}\left(\partial \boldsymbol{\Sigma}_{2 \mathrm{D}}+\partial \boldsymbol{\Sigma}_{2 \mathrm{D}}^{\top}\right) \Sigma_{12,3}.\label{eq:merged_covariance12_3_gradient}
\end{aligned}
\end{equation}

Consequently, the gradients $\partial \mu \in \mathbb{R}^{3}$ and $\partial \boldsymbol{\Sigma} \in \mathbb{R}^{3 \times 3}$ are obtained as:
\begin{equation}
\partial \mu=\begin{bmatrix}
\partial \mu_{12}\\
\partial \mu_{3}
\end{bmatrix}, \
\partial \boldsymbol{\Sigma}=\begin{bmatrix}
\partial \Sigma_{12,12} & \partial \Sigma_{12,3} \\
\partial \Sigma_{12,3}^{\top} & \partial \Sigma_{33}
\end{bmatrix}.\label{eq:3d_mean_gradient_and_3d_covariance_gradient}
\end{equation}

Referring to Eq.~\eqref{eq:3d_mean_3d_covariance_xyt_3d_gaussian_in_pixel_space}, the gradients of the mean $\partial \mu^{\prime} \in \mathbb{R}^{3}$ and the covariance $\partial \boldsymbol{\Sigma}^{\prime} \in \mathbb{R}^{3 \times 3}$ in the NDC space are derived as:
\begin{equation}
\partial \mu^{\prime}=\mathbf{L}^{\top} \partial \mu, \
\partial \boldsymbol{\Sigma}^{\prime}=\mathbf{L}^{\top} \partial \boldsymbol{\Sigma} \mathbf{L}.\label{eq:3d_mean_gradient_and_3d_covariance_gradient_in_ndc_space}
\end{equation}

Letting $\mathbf{R S}=\mathbf{M}$, we then have $\boldsymbol{\Sigma}^{\prime}=\mathbf{M} \mathbf{M}^{\top}$. The gradient $\partial \mathbf{M} \in \mathbb{R}^{3 \times 3}$ is derived as:
\begin{equation}
\partial \mathbf{M}=\left(\partial \boldsymbol{\Sigma}^{\prime}+\partial \boldsymbol{\Sigma}^{\prime \top}\right) \mathbf{M}.\label{eq:M_gradient_of_tile}
\end{equation}

Subsequently, the gradients $\partial \mathbf{R} \in \mathbb{R}^{3 \times 3}$ and $\partial \mathbf{S} \in \mathbb{R}^{3 \times 3}$ are derived as:
\begin{equation}
\partial \mathbf{R}=\partial \mathbf{M} \mathbf{S}^{\top}, \
\partial \mathbf{S}=\mathbf{R}^{\top} \partial \mathbf{M}.
\label{eq:rotation_gradient_and_scale_gradient}
\end{equation}

Therefore, the gradients $\partial s^{\prime} \in \mathbb{R}^{3}$ and $\partial q \in \mathbb{R}^{4}$ can be computed from $\partial \mathbf{S}$ and $\partial \mathbf{R}$ via Eqs. (45)--(47), as given in \cite{ye2025gsplat}. In summary, the loss gradients with respect to the XYT 3D Gaussian parameters $\partial \mu^{\prime}, \partial s^{\prime}, \partial q$, and $\partial c$ are derived.

\subsection{Slab-based GVF}
Since the rendering does not rely on depth sorting or projection transformations of Gaussian primitives and is performed through order-independent $\alpha$-blending, color synthesis can be directly operated and parallelized in the XYT 3D Gaussian field $\mathcal{G}(\mathbf{x})$, bypassing the conversion to the image plane.

\noindent\textbf{Rasterization.} Instead of calculating the inverse matrix $\boldsymbol{\Sigma}^{\prime-1} \in \mathbb{R}^{3 \times 3}$ from the 3D covariance $\boldsymbol{\Sigma}^{\prime}$, which may induce numerical instability, we start by constructing $\boldsymbol{\Sigma}^{\prime-1}$ directly from the parameters. Specifically, the inverse of the 3D covariance $\boldsymbol{\Sigma}^{\prime-1}$ in the NDC space can be derived using the inverse scale $\mathbf{S}^{-1} \in \mathbb{R}^{3 \times 3}$ and the rotation matrix $\mathbf{R} \in \text{SO}(3)$ (via Eq.~\eqref{eq:rotation} from the quaternion $q$) as follows:
\begin{equation}
\begin{aligned}
\boldsymbol{\Sigma}^{\prime-1} & =\left(\mathbf{R} \mathbf{S S}^{\top} \mathbf{R}^{\top}\right)^{-1}=\left(\mathbf{R}^{\top}\right)^{-1}\left(\mathbf{S S}^{\top}\right)^{-1} \mathbf{R}^{-1}\\
& =\mathbf{R}\left(\mathbf{S}^{\top}\right)^{-1} \mathbf{S}^{-1} \mathbf{R}^{\top}=\mathbf{R} \mathbf{S}^{-1}\left(\mathbf{S}^{-1}\right)^{\top} \mathbf{R}^{\top},\label{eq:3d_covariance_inverse_in_ndc_space}
\end{aligned}
\end{equation}
where the inverse scale is given by $\mathbf{S}^{-1}=\operatorname{diag}\left(s^{\prime-1}\right)$. As shown in Fig.~\ref{fig:pipeline}, the mean $\mu^{\prime}$ and the inverse covariance $\boldsymbol{\Sigma}^{\prime-1}$ in the NDC space are transformed into pixel space through a linear transformation, and the XYT 3D Gaussian $\mathcal{G}(\mathbf{x})$ is formulated at the actual scale:
\begin{equation}
\begin{aligned}
& \mu=\mathbf{L} \mu^{\prime}, \
\boldsymbol{\Sigma}^{-1}=\left(\mathbf{L} \boldsymbol{\Sigma}^{\prime} \mathbf{L}^{\top}\right)^{-1}=\mathbf{L}^{-1} \boldsymbol{\Sigma}^{\prime-1}\left(\mathbf{L}^{-1}\right)^{\top},  \\
& \mathcal{G}(\mathbf{x})=e^{-\frac{1}{2}(\mathbf{x}-\mu)^{\top} \boldsymbol{\Sigma}^{-1}(\mathbf{x}-\mu)}.\label{eq:3d_mean_and_3d_covariance_inverse_in_pixel_space}
\end{aligned}
\end{equation}

For the slab-based rasterization, video frames of a clip are rendered at a time. By partitioning the video volume into slabs with 3D indices, intersections between 3D Gaussians and slabs are detected based on the $3 \sigma$ range, and the Gaussian-slab pairs are assigned. Consequently, the expected color of each pixel $\mathcal{C}_{p}^{exp} \in \mathbb{R}^{3}$ can be synthesized through weighted $\alpha$-blending based on the spatiotemporal coordinates $\mathbf{x}=[x, y, t]^{\top} \in \mathbb{R}^{3}$ in the XYT 3D Gaussian video field, as follows:
\begin{equation}
\mathcal{C}_{p}^{exp}=\mathcal{C}_{p}^{acc} / \mathcal{O}_{p}^{acc}=\sum_{i \in N} c_{i} \alpha_{i} / \sum_{i \in N} \alpha_{i}, \alpha_{i}=\mathcal{G}_{i}(\mathbf{x}),\label{eq:expected_color_blending_of_slab}
\end{equation}
where $N$ represents the number of associated 3D Gaussians contributing to the queried point. As a result, the color loss $\mathcal{L}_{C}$ can be easily calculated via Eq.~\eqref{eq:loss} and employed for optimization. The slab-based GVF formulation simplifies the modeling process and inherently supports batch rendering.

\noindent\textbf{Gradients.} Similar to the gradient derivation in tile-based rasterization, the backpropagation of gradients begins with the accumulated color gradient $\partial \mathcal{C}_{p}^{acc}$ and the accumulated alpha gradient $\partial \mathcal{O}_{p}^{acc}$ of each pixel computed by automatic differentiation. The color gradient $\partial c$ and the alpha gradient $\partial \alpha$ are then computed by Eq.~\eqref{eq:color_gradient_and_alpha_gradient}.

We have $\alpha=\mathcal{G}$. Letting $\mathcal{G}=e^{-\sigma}$, the gradient $\partial \sigma \in \mathbb{R}$ is derived as:
\begin{equation}
\partial \sigma=-e^{-\sigma} \partial \alpha.
\label{eq:3d_sigma_gradient}
\end{equation}

From $\partial \sigma$, let $(\mathbf{x}-\mu)=\Delta$. The gradients $\partial \Delta \in \mathbb{R}^{3}$ and $\partial \boldsymbol{\Sigma}^{-1} \in \mathbb{R}^{3 \times 3}$ are derived as:
\begin{equation}
\begin{aligned}
& \partial \Delta=\boldsymbol{\Sigma}^{-1} \Delta \partial \sigma,  \\
& \partial \boldsymbol{\Sigma}^{-1}=\frac{1}{2} \Delta \Delta^{\top} \partial \sigma.\label{eq:3d_mean_gradient_and_3d_covariance_inverse_gradient}
\end{aligned}
\end{equation}

Since $\boldsymbol{\Sigma}^{-1}$ is not computed from $\boldsymbol{\Sigma}$ during forward rasterization, the covariance gradient $\partial \boldsymbol{\Sigma}$ does not need to be derived in backpropagation. Only the gradient of the 3D mean $\partial \mu \in \mathbb{R}^{3}$ is derived as:
\begin{equation}
\partial \mu=-\partial \Delta.\label{eq:3d_mean_gradient}
\end{equation}

Referring to Eq.~\eqref{eq:3d_mean_and_3d_covariance_inverse_in_pixel_space}, the gradients of the mean $\partial \mu^{\prime} \in \mathbb{R}^{3}$ and the inverse covariance $\partial \boldsymbol{\Sigma}^{\prime-1} \in \mathbb{R}^{3 \times 3}$ in the NDC space are directly derived as:
\begin{equation}
\partial \mu^{\prime}=\mathbf{L}^{\top} \partial \mu, \
\partial \boldsymbol{\Sigma}^{\prime-1}=\left(\mathbf{L}^{-1}\right)^{\top} \partial \boldsymbol{\Sigma}^{-1} \mathbf{L}^{-1}.\label{eq:3d_mean_gradient_and_3d_covariance_inverse_gradient_in_ndc_space}
\end{equation}

Referring to Eq.~\eqref{eq:3d_covariance_inverse_in_ndc_space}, let $\mathbf{R S}^{-1}=\mathbf{M}$. We then have $\boldsymbol{\Sigma}^{\prime-1}=\mathbf{M} \mathbf{M}^{\top}$. The gradient $\partial \mathbf{M} \in \mathbb{R}^{3 \times 3}$ is derived as:
\begin{equation}
\partial \mathbf{M}=\left(\partial \boldsymbol{\Sigma}^{\prime-1}+\left(\partial \boldsymbol{\Sigma}^{\prime-1}\right)^{\top}\right) \mathbf{M}.\label{eq:M_gradient_of_slab}
\end{equation}

Subsequently, the gradients $\partial \mathbf{R} \in \mathbb{R}^{3 \times 3}$ and $\partial \mathbf{S}^{-1} \in \mathbb{R}^{3 \times 3}$ are derived as:
\begin{equation}
\partial \mathbf{R}=\partial \mathbf{M}\left(\mathbf{S}^{-1}\right)^{\top}, \
\partial \mathbf{S}^{-1}=\mathbf{R}^{\top} \partial \mathbf{M}.\label{eq:rotation_gradient_and_scale_inverse_gradient}
\end{equation}

Thus, the gradient $\partial s^{\prime} \in \mathbb{R}^{3}$ is derived as:
\begin{equation}
\partial s_{i}^{\prime}=-s_{i}^{\prime-2} \partial \mathbf{S}_{ii}^{-1},\ i=1,2,3.\label{eq:scale_gradient}
\end{equation}

Consequently, the gradient $\partial q \in \mathbb{R}^{4}$ can be computed from $\partial \mathbf{R}$ via Eqs. (45) and (46), as given in \cite{ye2025gsplat}. In summary, the loss gradients with respect to the XYT 3D Gaussian parameters $\partial \mu^{\prime}, \partial s^{\prime}, \partial q$, and $\partial c$ are derived. Slab-based rasterization provides a more efficient formulation, in which the forward and backward gradient computations are simplified.

\subsection{Gaussian-tile and Gaussian-slab intersection}
Although the range of a Gaussian is infinite, considering all Gaussians for each pixel blending would incur an impractically high computational cost. 3DGS introduces two approximations to facilitate CUDA-friendly parallel computation: (i) considering only the contributions of Gaussians within the $99 \%$ confidence interval (the $3\sigma$ range), and (ii) partitioning the image into $16 \times 16$ pixel tiles, thereby reducing Gaussian-pixel intersection checks to fewer Gaussian-tile intersection checks.

\begin{figure}[t]
\setlength{\abovecaptionskip}{0pt} 
\setlength{\belowcaptionskip}{0pt} 
\centering\includegraphics[width=0.95\linewidth]{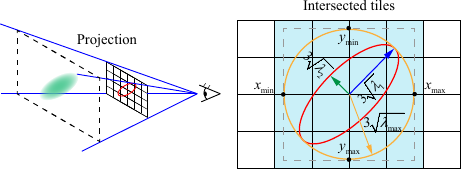}
\caption{Gaussian-tile intersection in 3DGS. The 3D Gaussian is projected onto the image plane. The axis-aligned bounding box (dashed line) is determined from the circumscribed circle derived via the eigenvalues of $\boldsymbol{\Sigma}_{2 \mathrm{D}}$. The blue regions indicate the tiles that the Gaussian contributes to.}\label{fig:projection}
\end{figure}

In 3DGS, the projection of a 3D Gaussian onto the image plane yields a 2D Gaussian $\mathcal{G}_{2 \mathrm{D}}$, as shown in Fig.~\ref{fig:projection}. The $3\sigma$ boundary of the 2D Gaussian corresponds to an ellipse whose major and minor axes have lengths of $3 \sqrt{\lambda_{1}}$ and $3 \sqrt{\lambda_{2}}$, respectively, where $\lambda_{1,2}$ are computed from the eigenvalues of the 2D Gaussian covariance $\boldsymbol{\Sigma}_{2\mathrm{D}}$:
\begin{equation}
\lambda_{1,2}=\frac{a+d}{2} \pm \sqrt{\left(\frac{a-d}{2}\right)^{2}+b^{2}},\ \boldsymbol{\Sigma}_{2 \mathrm{D}}=\begin{bmatrix}
a & b\\
c & d
\end{bmatrix}.\label{eq:eigenvalues_of_the_2d_Gaussian_covariance}
\end{equation}

Thus, the extent of the projected 2D Gaussian can be approximated by a circumscribed circle of radius $3 \sqrt{\lambda_{\text{max}}}$, where $\lambda_{\text{max}}=\text{max} \left(\lambda_{1}, \lambda_{2}\right)$. Based on this approximation, the boundary of the axis-aligned bounding box $x_{\text{min}}$, $x_{\text{max}}$, $y_{\text{min}}$, and $y_{\text{max}}$ are computed from the 2D mean $\mu_{2 \mathrm{D}}$ and the radius. Finally, the coordinates of the intersected tiles are determined.

Nevertheless, in the case of GVF, the aforementioned intersection-checking method exhibits two major limitations. First, for tile-based GVF, Eq.~\eqref{eq:2d_mean_and_2d_covariance} shows that the 2D covariance $\boldsymbol{\Sigma}_{2 \mathrm{D}}$ of a sliced Gaussian is independent of time. Consequently, for any time $t$, the radius of the circumscribed circle derived from $\boldsymbol{\Sigma}_{2\mathrm{D}}$ remains unchanged. When slicing at times far from the mean, the circumscribed circle becomes significantly larger than the actual $3 \sigma$ ellipse. Second, for slab-based GVF, approximating the $3 \sigma$ ellipsoid by a circumscribed sphere derived from the 3D covariance $\boldsymbol{\Sigma}$ leads to a sharp increase in the number of intersected slabs. This issue is particularly severe for elongated Gaussians, where the empty region of the circumscribed sphere is substantially larger than the actual ellipsoid, resulting in redundant computations.

\begin{figure}[t]
\setlength{\abovecaptionskip}{0pt} 
\setlength{\belowcaptionskip}{0pt} 
\centering\includegraphics[width=0.95\linewidth]{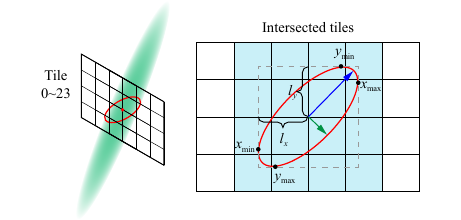}
\caption{Gaussian-tile intersection in tile-based GVF. The ellipse arises from the cross-section of the ellipsoid with the image plane rather than from the projection. A circumscribed rectangle is derived using the axis vectors of the ellipsoid to determine the axis-aligned bounding box.}\label{fig:gaussian_tile}
\end{figure}

Notably, the geometric meanings of scale and rotation correspond to the $1\sigma$ lengths of the principal axes and the orientation of the 3D Gaussian, respectively. Rather than determining the extent of the sliced 2D Gaussian or the 3D Gaussian through eigen-decomposition of the 2D or 3D covariance, we adopt an analytic geometry formulation and directly characterize the shape of the ellipse or ellipsoid. Specifically, the principal axis vectors $v^{\prime} \in \mathbb{R}^{3 \times 3}$ of the $3 \sigma$ ellipsoid in the NDC space can be expressed as:
\begin{equation}
v_{i}^{\prime}=3 s_{i}^{\prime} \cdot\left(\mathbf{R} e_{i}\right),\ i=1,2,3,\label{eq:principal_axis_vectors_in_ndc_space}
\end{equation}
where $e_{i}$ are the orthogonal basis vectors of $\mathbb{R}^{3}$. Through the linear transformation, the principal axis vectors $v \in \mathbb{R}^{3 \times 3}$ in pixel space are given by:
\begin{equation}
v=\mathbf{L} v^{\prime}.\label{eq:principal_axis_vectors_in_pixel_space}
\end{equation}

The projection lengths $\left\|v_{*}\right\|_{2}$ of the principal axis vectors onto the $x$, $y$, and $t$ directions are represented using the 2-Norm:
\begin{equation}
\left\|v_{*}\right\|_{2}=\sqrt{\sum_{i=1}^{3} v_{i, *}^{2}},\ 
* \in\{x, y, t\},\label{eq:projection_lengths_of_principal_axis_vectors}
\end{equation}
where $v_{i, *}$ denotes the component of vector $v_{i}$ along the $*$ direction. When slicing at time $t$, the projection lengths of the cross-sectional ellipse onto the $x$ and $y$ directions need to exclude the projection component $t_{*}$ associated with time:
\begin{equation}
t_{*}=\sum_{i=1}^{3} v_{i, *} \cdot v_{i, t},\ 
* \in\{x, y\}.\label{eq:t_component}
\end{equation}

As the slicing time varies, the cross-sectional ellipse is proportionally scaled, with the scaling factor $r$ given by:
\begin{equation}
r=\sqrt{\lambda}, \
\lambda=1-\frac{\Delta_{1 \mathrm{D}}^{2}}{\left\|v_{t}\right\|_{2}^{2}}.\label{eq:scaling_factor}
\end{equation}
From Eq.~\eqref{eq:scaling_factor}, the Gaussians that contribute to the frame at time $t$ can be explicitly extracted by applying the criterion $\lambda \geq 0$, which substantially reduces the computational cost. Moreover, the explicit correspondence between video frames and a subset of Gaussians is essential for streamable videos.

\begin{figure}[t]
\setlength{\abovecaptionskip}{0pt} 
\setlength{\belowcaptionskip}{0pt} 
\centering
\includegraphics[width=0.95\linewidth]{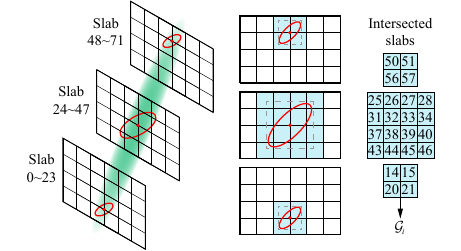}
\caption{Gaussian-slab intersection in slab-based GVF. The ellipses arise from the cross-sections of the ellipsoid with multiple image planes. For each plane, the circumscribed rectangle of the ellipse is derived. The 3D grid indices (flattened into 1D) of the slabs intersecting the bounding boxes are associated with the Gaussian.}
\label{fig:gaussian_slab}
\end{figure}

Finally, the projection lengths $l$ of the principal axis vectors of the cross-sectional ellipse along the $x$ and $y$ directions are given by:
\begin{equation}
l_{*}=r \cdot \sqrt{\left\|v_{*}\right\|_{2}^{2}-\frac{t_{*}^{2}}{\left\|v_{t}\right\|_{2}^{2}}}, \
* \in\{x, y\}.\label{eq:projection_lengths_of_cross-sectional_ellipse}
\end{equation}
As shown in Fig.~\ref{fig:gaussian_tile}, the major and minor axis vectors of the cross-sectional ellipse are computed. The range of the $3\sigma$ ellipse is determined by the projection lengths of these vectors onto the $x$ and $y$ directions. Intuitively, the ellipse is approximated by its circumscribed rectangle aligned with the ellipse. The boundary values of the axis-aligned bounding box are calculated using the projection lengths $l$ and the 2D mean $\mu_{2 \mathrm{D}}$ (computed from Eq.~\eqref{eq:2d_mean_and_2d_covariance}), given by:
\begin{equation}
\begin{aligned}
& x_{\text{max}}, x_{\text{min}}=\mu_{2\mathrm{D}, x} \pm l_{x}, \\
& y_{\text{max}}, y_{\text{min}}=\mu_{2\mathrm{D}, y} \pm l_{y}.
\label{eq:boundary_values}
\end{aligned}
\end{equation}
The determined extent is smaller and tighter than that computed in 3DGS, thereby reducing the number of Gaussian-tile pairs and improving rasterization efficiency.

\begin{algorithm}[t]\small
\SetAlgoLined
\caption{Gaussian-slab Intersection\&Association}
\label{algo1}

\KwIn{
Number of Gaussians $N$, mean of Gaussians $\mu_{*}$, projection lengths $\lVert v_{*} \rVert_{2}$ of the $3 \sigma$ ellipsoid, projection component along time $t_{*}$, number of intersected slabs $N_{s}$,
cumulative sum number of intersected slabs $N_{c}$, grid boundary of slab $b_{*}$
}
\KwParam{Block size $B_{*}$}
\KwOut{Gaussian indices $I$ with intersected slab indices $I_{s}$}

$tid \leftarrow \FuncSty{\textit{QueryThreadID}}()$\;

\If{$tid \geq N$ \textbf{or} $N_{s} \leq 0$}{
    \Return\;
}

$(s_{t,\min}, s_{t,\max}) \leftarrow
\FuncSty{\textit{SlabRangeT}}(\mu_{t}, \lVert v_{t} \rVert_{2}, b_{t}, B_{t})$\;
\tcp{get current index}
\eIf{$tid = 0$}{
    $id_{curr} \leftarrow 0$ 
}
{
    $id_{curr} \leftarrow N_{c}[tid-1]$\;
}

\For{$i$ in $[s_{t,\min}, s_{t,\max})$}{
    $\Delta_{1\mathrm{D}} \leftarrow i \cdot B_{t} - \mu_{t}$\;

    \tcp{Eq.~\eqref{eq:intersection_point}}
    $\mu_{2\mathrm{D},*} \leftarrow
    \FuncSty{\textit{IntersectPoint}}
    (\mu_{*}, \Delta_{1\mathrm{D}}, \lVert v_{t} \rVert_{2}, t_{*})$
    
    \tcp{Eq.~\eqref{eq:scaling_factor}}
    $r \leftarrow
    \FuncSty{\textit{ScalingFactor}}
    (\Delta_{1\mathrm{D}}, \lVert v_{t} \rVert_{2})$

    \tcp{Eq.~\eqref{eq:projection_lengths_of_cross-sectional_ellipse}}
    $l_{*} \leftarrow
    \FuncSty{\textit{ProjectionLength}}(r, \lVert v_{*} \rVert_{2}, t_{*})$
    
    \If{$l_{x} \leq 0$ \textbf{or} $l_{y} \leq 0$}{
        \Continue\;
    }

    $(s_{x,\min}, s_{x,\max}, s_{y,\min}, s_{y,\max}) \leftarrow
    \FuncSty{\textit{SlabRangeXY}}
    (\mu_{\mathrm{2D},*}, l_{*}, b_{*}, B_{*})$\;

    \For{$j$ in $[s_{y,\min}, s_{y,\max})$}{
        \For{$k$ in $[s_{x,\min}, s_{x,\max})$}{
            $I[id_{curr}] \leftarrow tid$\;

            $I_{s}[id_{curr}] \leftarrow (i \cdot b_{y} + j) \cdot b_{x} + k$\;

            $id_{curr} \leftarrow id_{curr} + 1$\;
        }
    }
}
\Return $(I, I_{s})$
\end{algorithm}

For slab-based GVF, the 3D spatiotemporal volume is partitioned into 3D slabs with a pixel size of $\alpha_{1} \times \alpha_{2} \times \alpha_{3}$. The index of each slab is determined by the 3D coordinates of the grid. For each layer, we perform the same computation of the cross-sectional ellipsoidal axis vectors as in tile-based GVF, thereby obtaining the approximate circumscribed rectangle for each layer, as illustrated in Fig.~\ref{fig:gaussian_slab}. The circumscribed rectangle varies with the size of the cross-sectional ellipse. Subsequently, the boundary values of the axis-aligned bounding box are used to determine the coordinate range of the intersected slabs. Finally, the one-dimensional flattened indices of all intersected slabs are associated with the corresponding 3D Gaussian.

Furthermore, we render a video clip within $\left[t_{\text{start}}, t_{\text{end}}\right)$ in the slab-based rasterization. The Gaussians contributing to the clip are extracted based on the projection length of the ellipsoidal axis vector along the $t$ direction, using the criterion:
\begin{equation}
\left(\mu_{t}+\left\|v_{t}\right\|_{2}>t_{\text{start}}\right) \wedge \left(\mu_{t}-\left\|v_{t}\right\|_{2}<t_{\text{end}}-1\right).\label{eq:slab_criterion}
\end{equation}

In addition, since slab-based rasterization does not involve computing $\mu_{2 \mathrm{D}}$ by slicing the Gaussian, we instead determine $\mu_{2 \mathrm{D}}$ by calculating the intersection point of the axis vector with the frame plane, as given by:
\begin{equation}
\mu_{2 \mathrm{D}, *}=\mu_{*}+\frac{\Delta_{1 \mathrm{D}}}{\left\|v_{t}\right\|_{2}^{2}} \cdot t_{*}, \
* \in\{x, y\}.\label{eq:intersection_point}
\end{equation}

The detailed algorithm flow for Gaussian-slab intersection and pair association is illustrated in Algorithm~\ref{algo1}.

\subsection{Sliding Chunk and Densification}
\begin{figure}[t]
\setlength{\abovecaptionskip}{0pt} 
\setlength{\belowcaptionskip}{0pt} 
\centering\includegraphics[width=0.75\linewidth]{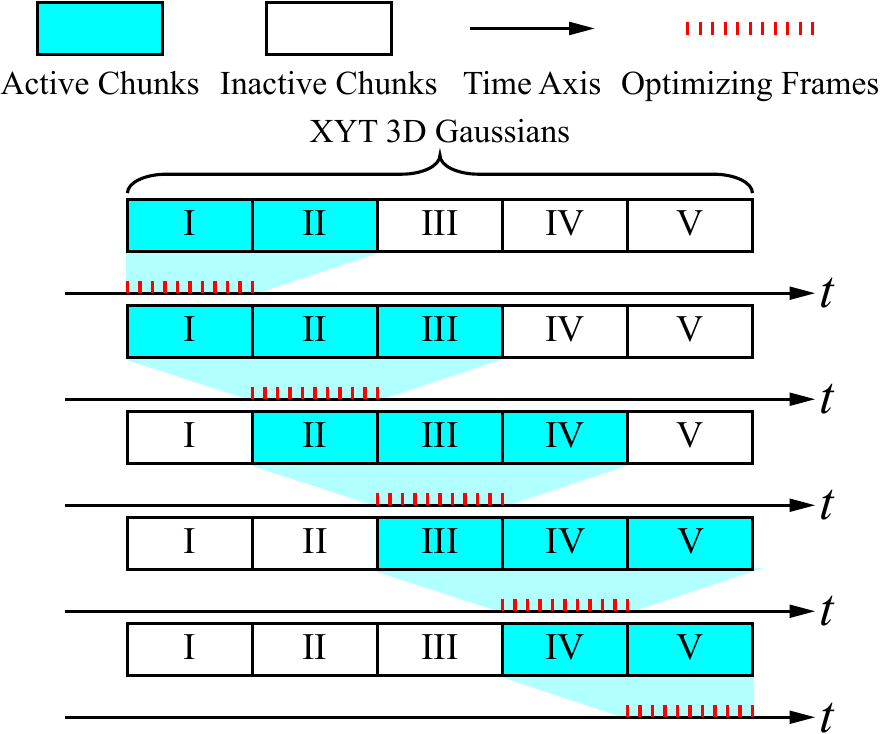}
\caption{Sliding chunk training strategy. At each frame training step, only chunks $i-1$, $i$, and $i+1$ are merged and optimized, ensuring that at most 3 chunks are fed into the renderer and improving rendering efficiency. The overlap in the sliding optimization preserves model continuity.}
\label{fig:sliding_chunk}
\end{figure}

Considering that only a negligible fraction of neighboring-frame Gaussians contributes to frame $t$, feeding all Gaussians into CUDA for rasterization is inefficient. In long-sequence training, such computational redundancy becomes prohibitive, leading to a nonlinear increase in training time. To address this issue, we adopt a sliding chunk training strategy, as illustrated in Fig.~\ref{fig:sliding_chunk}. During initialization, the XYT 3D Gaussians are partitioned into multiple chunks according to a predefined chunk size. Only the Gaussians within the chunks relevant to the frame being optimized are activated and participate in training. To ensure continuity and consistency across adjacent chunks, the current chunk is merged with its neighboring chunks on both sides before being fed into CUDA. This strategy ensures that training time scales linearly with video length, inherently supports distributed parallel training, and holds great potential for learning long-sequence video content.

To capture the high-frequency features of the video, Gaussians are densified in regions with rich texture details. Inspired by 3DGS, we track the spatiotemporal positional gradients of each XYT Gaussian primitive in active chunks during training. If the accumulated spatiotemporal positional gradient $\nabla \mu^{\prime}$ for a primitive exceed a threshold $\mathcal{T}$, a Gaussian is cloned at the same position by the criterion:
\begin{equation}
\nabla \mu^{\prime}=\frac{1}{n} \sum\left\|\partial \mu^{\prime}\right\|_{2}>\mathcal{T},\label{eq:densification_criterion}
\end{equation}
where $n$ denotes the number of iterations.

\section{Experimental Results and Discussions}
To assess the effectiveness of GVF in video representation, we evaluate it on several challenging public datasets, compare it with recent INR-based and Gaussian splatting-based SOTA methods, and further validate its generality in representing artificial films from the Internet, such as special-effects films and animated films. In addition, we perform ablation studies to analyze the effects of different components.

\subsection{Experimental Setup}
\subsubsection{Baselines}
We conduct a comparative analysis of GVF against two categories of baseline methods: INR-based and Gaussian splatting-based approaches. For the former, we compare three advanced works: HNeRV \cite{chen2023hnerv}, BNeRV \cite{zhang2024boosting}, and HiNeRV \cite{kwan2023hinerv}. For the latter, we benchmark against three impressive methods: D2GV \cite{liu2025d2gv}, GSVC \cite{wang2025gsvc}, and VeGaS \cite{smolak2025vegas}. To ensure consistency, we reproduce the results using the official code with the default experimental parameters and present the average results across 5 runs for all evaluations.

\subsubsection{Datasets}
We conduct experiments on two challenging datasets: the UVG \cite{mercat2020uvg} and DAVIS validation \cite{perazzi2016benchmark} datasets. The UVG dataset comprises seven 1080p video sequences, with corresponding 4K versions, serving as a comprehensive benchmark for evaluating videos with rich and fine textures. The DAVIS validation dataset is a high-quality video collection of 20 sequences at 1080p resolution, with corresponding 480p versions, enabling extensive evaluation of occlusion, blur, large motion, and appearance changes in videos. For both datasets, we use the 1080p versions for training, whereas the 4K version of UVG and the 480p version of DAVIS are reserved for super-resolution and low-resolution rendering evaluation. Furthermore, we selected three 1080p video clips from artificially produced films, including \textit{Warriors} (a League of Legends CG game film), \textit{Nobody} (a hand-drawn style animation), and \textit{Transformers: Age of Extinction} (a special-effects film), to demonstrate the generality of GVF for video learning across diverse categories.

\subsubsection{Metrics}
For the evaluation of rendering quality, three standard photometric metrics are considered: PSNR (dB), SSIM \cite{wang2004image}, and LPIPS \cite{zhang2018unreasonable}. For computational efficiency, we measure the average training time (min) and FPS as the rendering speed. For memory consumption and storage size, we report the peak GPU memory usage (Mem., GB) during training and the total number of parameters (Param., in millions, M) of the video model.

\subsubsection{Implementation Details}
We implement GVF in PyTorch \cite{paszke2019pytorch}, with the forward and backward rasterization processes achieved in CUDA kernels for efficient parallelization. For initialization, points are uniformly sampled from the video at intervals of $\Delta w$, $\Delta h$, and $\Delta t$, set to 12, 12, 3 in UVG and 6, 6, 3 in DAVIS and artificial films. Each video model is splited with 15 chunk size and trained for 1000 epochs, with densification (threshold $\mathcal{T}=4 \times 10^{-5}$) applied at epoch 500. We use the Adam optimizer \cite{kingma2014adam} with learning rates of $7 \times 10^{-5}$, $2 \times 10^{-3}$, $4 \times 10^{-4}$, and $1 \times 10^{-3}$ for $\mu^{\prime}$, $s^{\prime}$, $q$, and $c$ in the tile-based GVF, and $3 \times 10^{-4}$, $7 \times 10^{-3}$, $1 \times 10^{-3}$, and $6 \times 10^{-3}$ in the slab-based GVF. All experiments are conducted on a desktop computer with an AMD EPYC 7542 CPU and an NVIDIA RTX 3090 GPU.

\subsection{Rendering Performance}
\subsubsection{Evaluation}
Tab.~\ref{tab:uvg_render} shows the comparison of rendering results for different video representations on the UVG dataset. In more than half of the sequences, our methods achieve superior rendering performance. On average, compared with HiNeRV, our tile-based and slab-based GVF improve PSNR by 1.03 dB and 2.36 dB, increase SSIM by 0.015 and 0.021, and reduce LPIPS by 0.027 and 0.039, respectively. The only sequence where our methods perform slightly worse is \texttt{HoneyBee}, which contains mostly static objects and only one small moving bee.

\begin{figure*}[t]
\setlength{\abovecaptionskip}{0pt} 
\setlength{\belowcaptionskip}{0pt} 
\centering\includegraphics[width=0.95\linewidth]{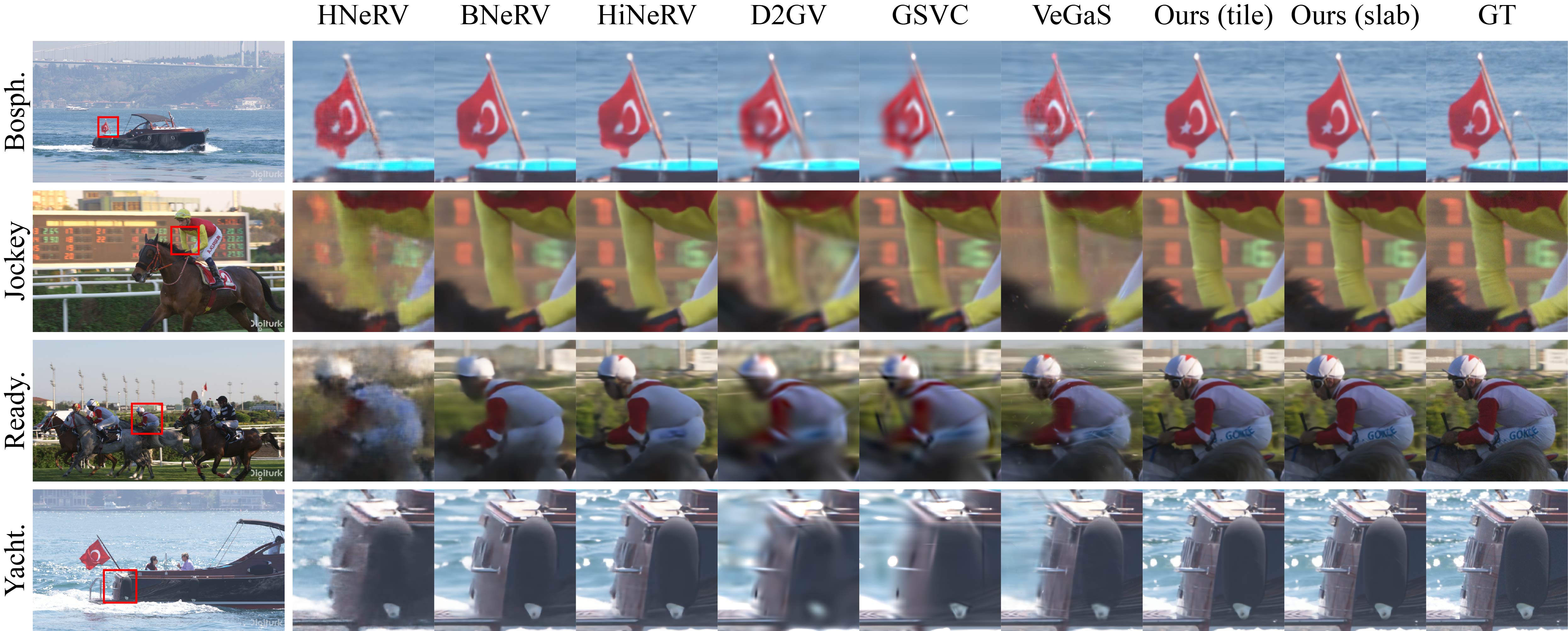}
\caption{Qualitative comparison of video rendering results from different methods across four sequences in the UVG dataset. The rendering quality of our methods is closer to that of the ground-truth (GT) video, exhibiting fewer artifacts and less visual degradation.}\label{fig:uvg_render_vis}
\end{figure*}

\begin{table}[t]
\setlength{\abovecaptionskip}{0pt} 
\setlength{\belowcaptionskip}{0pt} 
\centering
\tabcolsep=1pt
\caption{Quantitative comparison of rendering performance \\ on the UVG dataset.}
\label{tab:uvg_render}
{
\begin{threeparttable}
\begin{tabular}{cccccccccc}
\toprule
Method & Metric & Beauty & Bosph. & Honey. & Jockey & Ready. & Shake. & Yacht. & Avg. \\
\midrule
\multirow{3}{*}{HNeRV} & PSNR$\uparrow$ & 33.27 & 33.76 & 39.07 & 32.08 & 25.28 & 34.48 & 28.16 & 32.30 \\
& SSIM$\uparrow$ & 0.767 & 0.883 & 0.937 & 0.868 & 0.750 & 0.882 & 0.792 & 0.840 \\
& LPIPS$\downarrow$ & 0.545 & 0.218 & 0.156 & 0.349 & 0.370 & 0.266 & 0.320 & 0.318 \\
\midrule
\multirow{3}{*}{BNeRV} & PSNR$\uparrow$ & 33.86 & 36.44 & \underline{39.67} & 34.48 & 28.47 & \underline{36.04} & 29.51 & 34.07 \\
& SSIM$\uparrow$ & 0.780 & 0.925 & \underline{0.941} & 0.896 & 0.846 & \underline{0.906} & 0.840 & 0.876 \\
& LPIPS$\downarrow$ & 0.552 & 0.145 & \textbf{0.150} & 0.305 & 0.240 & \textbf{0.210} & 0.267 & 0.267 \\\midrule
\multirow{3}{*}{HiNeRV} & PSNR$\uparrow$ & 34.07 & 38.60 & \textbf{39.67} & 36.06 & 31.35 & 35.75 & 30.85 & 35.19 \\
& SSIM$\uparrow$ & 0.785 & 0.950 & \textbf{0.941} & 0.910 & 0.905 & \textbf{0.907} & 0.881 & 0.897 \\
& LPIPS$\downarrow$ & 0.517 & 0.095 & \underline{0.151} & 0.287 & 0.148 & 0.214 & 0.186 & 0.228 \\\midrule
\multirow{3}{*}{D2GV} & PSNR$\uparrow$ & 33.94 & 32.94 & 38.05 & 33.31 & 27.01 & 34.58 & 28.38 & 32.60 \\
& SSIM$\uparrow$ & 0.780 & 0.872 & 0.929 & 0.880 & 0.797 & 0.878 & 0.810 & 0.849 \\
& LPIPS$\downarrow$ & 0.528 & 0.339 & 0.168 & 0.361 & 0.374 & 0.281 & 0.372 & 0.346 \\\midrule
\multirow{3}{*}{GSVC} & PSNR$\uparrow$ & 34.34 & 34.13 & 35.11 & 37.26 & 28.20 & 31.74 & 30.13 & 32.99 \\
& SSIM$\uparrow$ & 0.787 & 0.894 & 0.902 & 0.910 & 0.818 & 0.820 & 0.849 & 0.854 \\
& LPIPS$\downarrow$ & 0.581 & 0.245 & 0.215 & 0.290 & 0.322 & 0.384 & 0.271 & 0.330 \\\midrule
\multirow{3}{*}{VeGaS} & PSNR$\uparrow$ & 31.86 & 35.31 & 36.76 & 24.63 & 24.29 & 32.68 & 27.63 & 30.45 \\
& SSIM$\uparrow$ & 0.764 & 0.922 & 0.926 & 0.848 & 0.811 & 0.860 & 0.826 & 0.851 \\
& LPIPS$\downarrow$ & 0.551 & 0.157 & 0.168 & 0.424 & 0.304 & 0.283 & 0.323 & 0.316 \\\midrule
\multirow{3}{*}{Ours (tile)} & PSNR$\uparrow$ & \underline{34.63} & \underline{39.15} & 37.20 & \underline{38.12} & \underline{34.44} & 35.32 & \underline{34.68} & \underline{36.22} \\
& SSIM$\uparrow$ & \underline{0.799} & \underline{0.957} & 0.930 & \underline{0.923} & \underline{0.938} & 0.899 & \underline{0.939} & \underline{0.912} \\
& LPIPS$\downarrow$ & \underline{0.478} & \underline{0.084} & 0.166 & \underline{0.258} & \underline{0.092} & 0.227 & \underline{0.102} & \underline{0.201} \\\midrule
\multirow{3}{*}{Ours (slab)} & PSNR$\uparrow$ & \textbf{34.84} & \textbf{41.30} & 38.42 & \textbf{39.07} & \textbf{37.18} & \textbf{36.16} & \textbf{35.88} & \textbf{37.55} \\
& SSIM$\uparrow$ & \textbf{0.803} & \textbf{0.965} & 0.934 & \textbf{0.925} & \textbf{0.951} & 0.904 & \textbf{0.947} & \textbf{0.918} \\
& LPIPS$\downarrow$ & \textbf{0.472} & \textbf{0.064} & 0.159 & \textbf{0.257} & \textbf{0.073} & \underline{0.214} & \textbf{0.088} & \textbf{0.189} \\
\bottomrule
\end{tabular}
\begin{tablenotes}[flushleft]
\footnotesize
\item
\begin{minipage}[t]{\linewidth}
Our methods achieve SOTA performance on most video sequences, surpassing both the latest INR-based and Gaussian splatting-based representations. For each metric, $\uparrow$ indicates that higher values are better, while $\downarrow$ indicates that lower values are better. Best values are highlighted in \textbf{bold}, and second-best values are \underline{underlined}. The same convention is adopted throughout all tables in this paper.
\end{minipage}
\end{tablenotes}
\end{threeparttable}
}
\end{table}

A visual comparison of rendered videos from different methods on the UVG dataset is presented in Fig.~\ref{fig:uvg_render_vis}. In terms of texture detail representation, our approach produces clearer and less blurred results than competing methods. For instance, the star on the flag, the folds in clothing, the jockeys, and the stern of the boat are all rendered reasonably well. The XYT 3D Gaussian representation demonstrates a distinct advantage in capturing sharp and fine-grained video details.

\begin{figure*}[t]
\setlength{\abovecaptionskip}{0pt} 
\setlength{\belowcaptionskip}{0pt} 
\centering\includegraphics[width=0.99\linewidth]{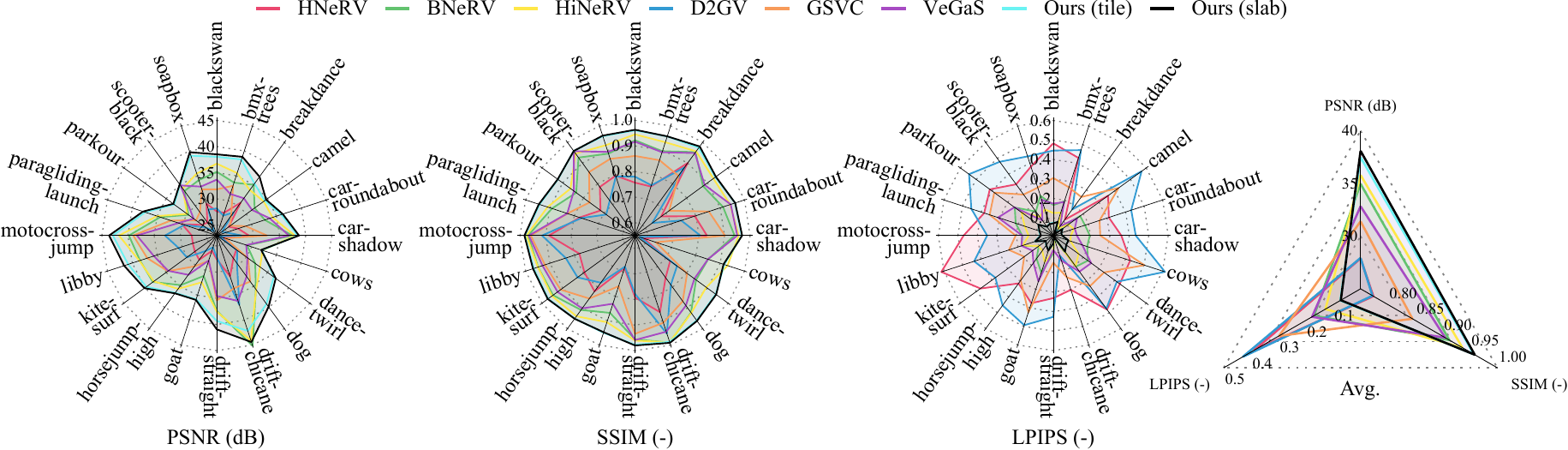}
\caption{Quantitative comparison of PSNR, SSIM, and LPIPS rendering metrics for each sequence and the averaged results on the DAVIS dataset. Both the tile-based and slab-based variants of GVF deliver significant improvements in rendering quality for nearly all videos in the dataset.}\label{fig:davis_render_plot}
\end{figure*}

Fig.~\ref{fig:davis_render_plot} compares the rendering results of different methods across individual videos in the DAVIS dataset, as well as the overall average. GVF achieves superior rendering performance in $90\%$ (18 out of 20) of the videos compared with the other approaches. Relative to HiNeRV, tile-based and slab-based GVF improve PSNR by 1.69 dB and 2.29 dB, increase SSIM by 0.021 and 0.023, and reduce LPIPS by 0.055 and 0.056, respectively. Furthermore, the slab-based method outperforms the tile-based method by 0.69 dB in PSNR while maintaining similar SSIM and LPIPS.

\begin{figure*}[t]
\setlength{\abovecaptionskip}{0pt} 
\setlength{\belowcaptionskip}{0pt} 
\centering\includegraphics[width=0.95\linewidth]{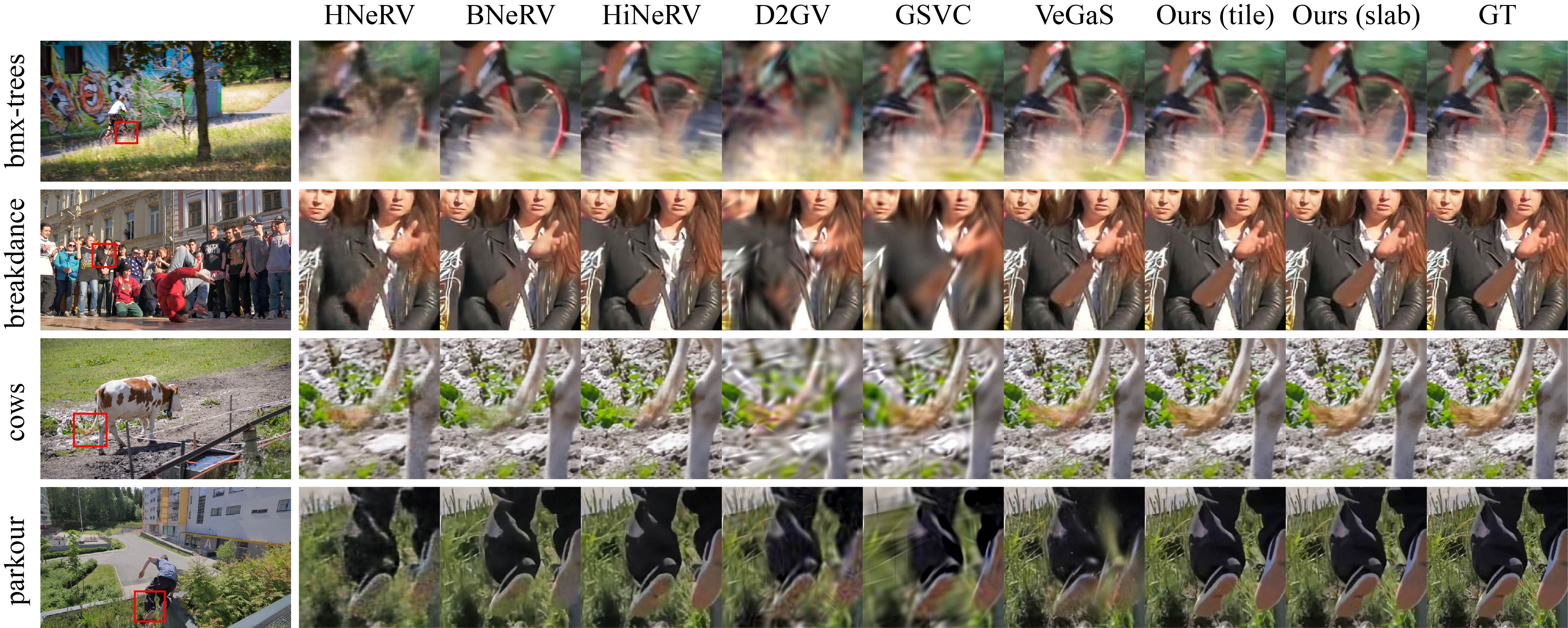}
\caption{Qualitative comparison of video rendering results from different methods across four sequences in the DAVIS dataset. Both the tile-based and slab-based variants of GVF render fast-moving objects in the videos without missing parts or blurring.}\label{fig:davis_render_vis}
\end{figure*}

The rendering results of different methods on the DAVIS dataset are visualized in Fig.~\ref{fig:davis_render_vis}. For videos content with large motion, GVF prevents the missing parts and blurring effects observed in other methods. For example, unlike the missing arm in \texttt{breakdance} and the missing tail in \texttt{cows} produced by other approaches, as well as the blurred wheels in \texttt{bmx-trees} and the blurred legs in \texttt{parkour}, our methods render these regions clearly and completely. GVF demonstrates stronger robustness to large-motion objects in videos.

\begin{figure}[!ht]
\setlength{\abovecaptionskip}{0pt} 
\setlength{\belowcaptionskip}{0pt} 
\centering\includegraphics[width=0.9\linewidth]{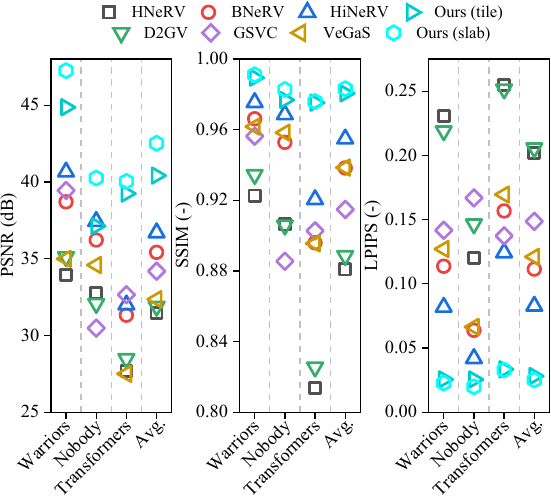}
\caption{Quantitative comparison of PSNR, SSIM, and LPIPS rendering metrics for each sequence, along with the averaged results on the artificial films. GVF, as a generic representation for videos, can represent arbitrary forms of artificial films with high rendering performance.}
\label{fig:custom_render_plot}
\end{figure}

Fig.~\ref{fig:custom_render_plot} shows the rendering evaluation of different representation methods on three selected artificial films. On average, compared with HiNeRV, the tile-based and slab-based GVF achieve impressive improvements in PSNR, with increases of 3.72 dB and 5.82 dB, respectively. In addition, the two methods increase SSIM by 0.026 and 0.028, and reduce LPIPS by 0.055 and 0.058. Both methods achieve PSNR values above 35 dB for all artificial films. This demonstrates the generality and applicability of GVF for representing arbitrary videos.

\begin{figure*}[!ht]
\setlength{\abovecaptionskip}{0pt} 
\setlength{\belowcaptionskip}{0pt} 
\centering\includegraphics[width=0.95\linewidth]{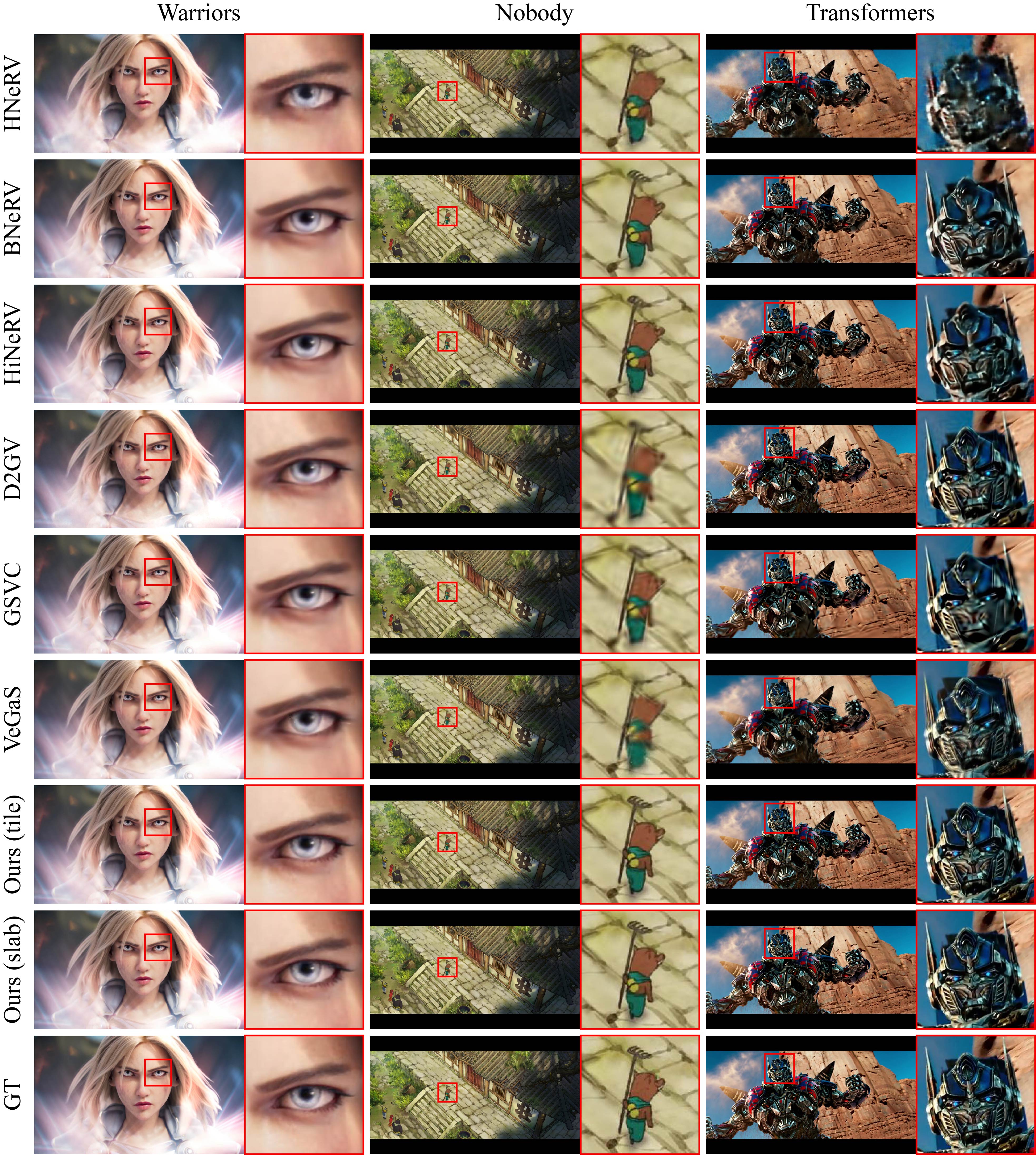}
\caption{Qualitative comparison of video rendering results from different methods on the artificial films. GVF exhibits superior rendering quality for synthesized lighting, materials, hair, and special effects in virtual videos.}
\label{fig:custom_render_vis}
\end{figure*}

The rendering results of different methods on artificial films are illustrated in Fig.~\ref{fig:custom_render_vis}. For special-effects and 2D animations, GVF provides more accurate textures. For example, it successfully captures the eyelashes in \texttt{Warriors}, the distant moving character in \texttt{Nobody}, and the tiny head components in \texttt{Transformers}. Both the tile-based and slab-based variants of GVF demonstrate detailed rendering and effective capture of high-frequency features in artificial films.

\subsubsection{Discussions}
Due to the powerful synthesis of low- and high-frequency features by 3D Gaussian primitives, evaluations on both captured videos and artificial films indicate that GVF achieves SOTA rendering performance compared with neural networks and 2D Gaussians. It can reproduce fine details and large-motion objects clearly and accurately without missing parts or blurring. Both the tile-based and slab-based methods can reconstruct continuous video fields with minimal degradation in visual quality.

\subsection{Computational Efficiency}
\subsubsection{Evaluation}
Tab.~\ref{tab:uvg_efficiency} summarizes the training time and rendering FPS of various methods on the UVG dataset. On average, INR-based methods deliver frame rates below 100 FPS at 1080p, whereas Gaussian splatting-based methods reach several hundred FPS. In particular, GVF attains tile rendering and slab rendering frame rates that exceed those of GSVC by 42.16 and 294.42, respectively. Moreover, it requires the least training time, with the two variants being 19.09 min and 27.01 min shorter than VeGaS.

\begin{table}[t]
\setlength{\abovecaptionskip}{0pt} 
\setlength{\belowcaptionskip}{0pt} 
\centering
\tabcolsep=1pt
\caption{Quantitative comparison of computational efficiency \\ on the UVG dataset.}
\label{tab:uvg_efficiency}
{
\begin{threeparttable}
\begin{tabular}{cccccccccc}
\toprule
Method & Metric & Beauty & Bosph. & Honey. & Jockey & Ready. & Shake. & Yacht. & Avg. \\
\midrule
\multirow{2}{*}{HNeRV} & Time$\downarrow$ & 236.06 & 237.60 & 239.63 & 235.61 & 238.43 & 147.75 & 232.82 & 223.99 \\
& FPS$\uparrow$ & 54.88 & 54.99 & 54.75 & 54.86 & 54.73 & 41.36 & 54.72 & 52.90 \\
\midrule\multirow{2}{*}{BNeRV} & Time$\downarrow$ & 716.91 & 720.11 & 717.33 & 717.18 & 709.22 & 474.80 & 713.92 & 681.35 \\
& FPS$\uparrow$ & 15.27 & 15.25 & 15.31 & 15.39 & 15.40 & 12.59 & 15.41 & 14.95 \\
\midrule\multirow{2}{*}{HiNeRV} & Time$\downarrow$ & 457.03 & 456.98 & 456.48 & 455.60 & 456.07 & 229.83 & 453.83 & 423.69 \\
& FPS$\uparrow$ & 21.38 & 21.38 & 21.38 & 21.38 & 21.38 & 21.39 & 21.38 & 21.38 \\
\midrule\multirow{2}{*}{D2GV} & Time$\downarrow$ & 475.59 & 478.99 & 430.37 & 429.57 & 430.58 & 212.04 & 438.94 & 413.73 \\
& FPS$\uparrow$ & 251.94 & 244.87 & 248.14 & 246.12 & 240.42 & 251.89 & 237.26 & 245.80 \\
\midrule\multirow{2}{*}{GSVC} & Time$\downarrow$ & 464.31 & 294.92 & 198.61 & 683.67 & 744.52 & 273.09 & 516.43 & 453.65 \\
& FPS$\uparrow$ & 753.21 & 594.52 & \textbf{850.22} & 585.75 & 500.28 & 617.61 & 551.03 & 636.09 \\
\midrule\multirow{2}{*}{VeGaS} & Time$\downarrow$ & 65.46 & 112.09 & \textbf{70.16} & 95.95 & 103.30 & 68.59 & 104.82 & 88.63 \\
& FPS$\uparrow$ & 207.98 & 55.53 & 134.51 & 82.91 & 67.44 & 99.21 & 71.42 & 102.72 \\\midrule
Ours & Time$\downarrow$ & \underline{63.73} & \textbf{80.03} & 86.51 & \underline{68.44} & \underline{75.39} & \underline{39.19} & \underline{73.44} & \underline{69.53} \\
(tile) &  FPS$\uparrow$ & \underline{848.04} & \underline{623.34} & 592.32 & \underline{713.35} & \underline{638.74} & \underline{643.72} & \underline{688.19} & \underline{678.24} \\\midrule
Ours& Time$\downarrow$  & \textbf{49.16} & \underline{80.87} & \underline{78.35} & \textbf{55.25} & \textbf{66.66} & \textbf{36.00} & \textbf{65.01} & \textbf{61.62} \\
 (slab) & FPS$\uparrow$ & \textbf{1364.48} & \textbf{716.79} & \underline{777.23} & \textbf{1067.14} & \textbf{834.67} & \textbf{843.24} & \textbf{910.04} & \textbf{930.51} \\
\bottomrule
\end{tabular}
\begin{tablenotes}[flushleft]
\footnotesize
\item
\begin{minipage}[t]{\linewidth}
Our tile-based and slab-based GVF achieve remarkable rendering frame rates with the shortest training time, demonstrating superior computational efficiency over other methods.
\end{minipage}
\end{tablenotes}
\end{threeparttable}
}
\end{table}

\begin{figure}[t]
\setlength{\abovecaptionskip}{0pt} 
\setlength{\belowcaptionskip}{0pt} 
\centering\includegraphics[width=\linewidth]{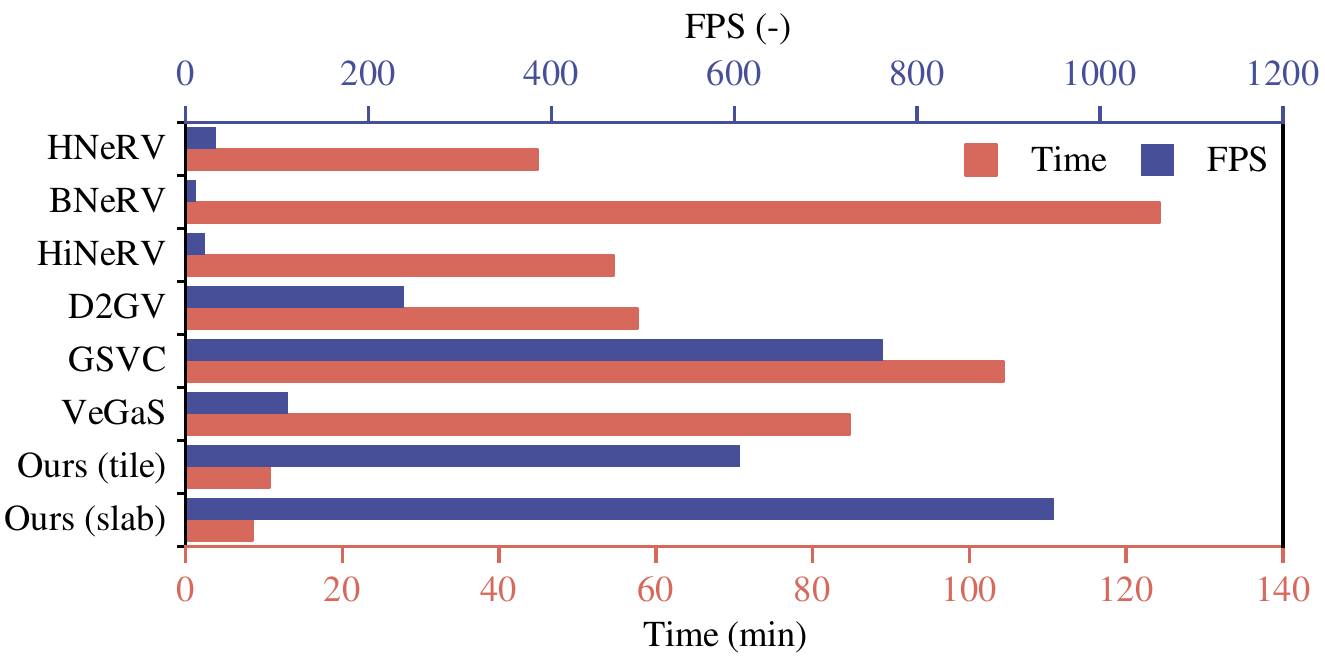}
\caption{Quantitative comparison of the averaged results for computational efficiency on the DAVIS dataset. At 1080p resolution, the tile-based and slab-based variants of GVF achieve rendering speeds exceeding 600 FPS and 900 FPS, respectively, while requiring only about 10 min of training time.}
\label{fig:davis_efficiency_plot}
\end{figure}

A comparison of training time and rendering frame rates across different methods on the DAVIS dataset is presented in Fig.~\ref{fig:davis_efficiency_plot}. The slab-based GVF achieves the highest frame rate with the shortest training time, requiring only $0.19\times$ the training time of HNeRV while reaching 948.27 FPS. The tile-based GVF takes just 2.14 min longer than the slab-based variant and delivers a competitive rendering speed of 605.70 FPS, ranking only below GSVC, which renders images frame-by-frame using 2D Gaussian primitives.

\begin{figure}[t]
\setlength{\abovecaptionskip}{0pt} 
\setlength{\belowcaptionskip}{0pt} 
\centering\includegraphics[width=0.825\linewidth]{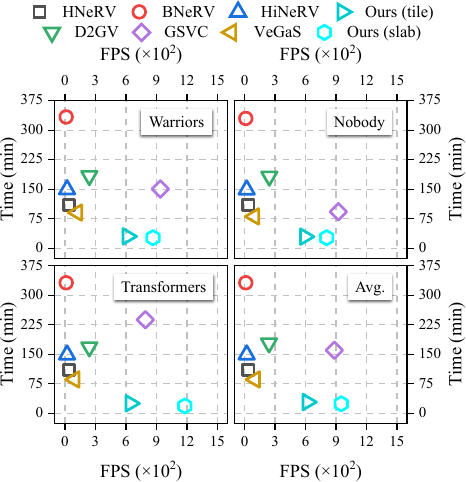}
\caption{Quantitative comparison of computational efficiency for each sequence, along with the averaged results on the artificial films. Compared with previous advanced methods, GVF exhibits significant improvements in both training and rendering efficiency, facilitated by the efficient parallelization capabilities of CUDA.}
\label{fig:custom_efficiency_plot}
\end{figure}

Fig.~\ref{fig:custom_efficiency_plot} compares the computational efficiency of different methods on artificial films. For the representation of arbitrary videos, GVF achieves convergence of video field reconstruction with the lowest training time cost. In terms of rendering frame rates, both methods are slightly lower than GSVC on \texttt{Warriors} and \texttt{Nobody} but still satisfactory. On \texttt{Transformers}, the slab-based GVF achieves an impressive rendering speed, reaching 1180.63 FPS. On average, the tile-based and slab-based variants achieve rendering frame rates of 619.11 FPS and 951.98 FPS, respectively.

\subsubsection{Discussions}
INR-based methods, such as HNeRV, BNeRV, and HiNeRV, rely on implicit networks for video representation, where all parameters of the network are involved in training, leading to slow training and rendering. In contrast, GSVC utilizes 2D Gaussian primitives, each with only 8 parameters, and trains single-frame Gaussians, thereby achieving rendering speeds of several hundred FPS. However, since each frame is rendered independently without temporal correlation, convergence is slow and the overall training time increases. VeGaS employs 3DGS with 14 parameters per primitive in canonical space, but redundant operations such as projection transformation and depth sorting remain. Our GVF uses 13 parameters per primitive, with chunk partitioning ensuring that only Gaussians near the current frame participate in training. Training on a consistent and continuous XYT Gaussian field enhances temporal correlation, which accelerates convergence. Consequently, both the tile-based and slab-based variants of GVF achieve superior computational efficiency.

\subsection{Model Complexity}
\subsubsection{Evaluation}
The peak GPU memory usage and parameter counts of different methods on the UVG dataset are reported in Tab.~\ref{tab:uvg_complexity}. In general, INR-based methods have fewer parameters but extremely high memory consumption. Their parameter counts can be controlled at around 3 M, yet peak GPU memory usage generally exceeds 8 GB. In contrast, our method requires more parameters but consumes less memory. The memory usage of tile-based GVF is only 0.26 GB higher than that of GSVC, which treats videos as a set of independent images during training.

\begin{table}[t]
\setlength{\abovecaptionskip}{0pt} 
\setlength{\belowcaptionskip}{0pt} 
\centering
\tabcolsep=1pt
\caption{Quantitative comparison of model complexity \\ on the UVG dataset.}
\label{tab:uvg_complexity}
{
\begin{threeparttable}
\begin{tabular}{cccccccccc}
\toprule
Method & Metric & Beauty & Bosph. & Honey. & Jockey & Ready. & Shake. & Yacht. & Avg. \\
\midrule
\multirow{2}{*}{HNeRV} & Mem.$\downarrow$ & 8.28 & 8.28 & 8.28 & 8.28 & 8.28 & 11.22 & 8.28 & 8.70 \\
& Param.$\downarrow$ & \textbf{2.95} & \textbf{2.95} & \textbf{2.95} & \textbf{2.95} & \textbf{2.95} & \textbf{2.96} & \textbf{2.95} & \textbf{2.95} \\
\midrule\multirow{2}{*}{BNeRV} & Mem.$\downarrow$ & 10.09 & 10.09 & 10.09 & 10.09 & 10.09 & 11.19 & 10.09 & 10.24 \\
& Param.$\downarrow$ & 3.24 & 3.24 & 3.24 & 3.24 & 3.24 & 3.34 & 3.24 & 3.26 \\
\midrule\multirow{2}{*}{HiNeRV} & Mem.$\downarrow$ & 10.71 & 10.99 & 10.99 & 10.99 & 10.99 & 11.02 & 10.99 & 10.95 \\
& Param.$\downarrow$ & \underline{3.19} & \underline{3.19} & \underline{3.19} & \underline{3.19} & \underline{3.19} & \underline{3.08} & \underline{3.19} & \underline{3.17} \\
\midrule\multirow{2}{*}{D2GV} & Mem.$\downarrow$ & 1.04 & 1.04 & 1.04 & \underline{1.04} & \underline{1.04} & 1.04 & 1.04 & 1.04 \\
& Param.$\downarrow$ & 19.03 & 19.03 & 19.03 & 19.03 & 19.03 & 9.51 & 19.03 & 17.67 \\
\midrule\multirow{2}{*}{GSVC} & Mem.$\downarrow$ & \textbf{0.51} & \textbf{0.51} & \textbf{0.51} & \textbf{0.51} & \textbf{0.51} & 0.42 & \textbf{0.51} & \textbf{0.50} \\
& Param.$\downarrow$ & 48.60 & 48.60 & 48.60 & 48.60 & 48.60 & 24.30 & 48.60 & 45.13 \\
\midrule\multirow{2}{*}{VeGaS} & Mem.$\downarrow$ & 3.21 & 22.82 & 11.92 & 16.79 & 10.35 & 8.26 & 16.91 & 12.89 \\
& Param.$\downarrow$ & 8.41 & 8.27 & 5.66 & 13.33 & 48.63 & 5.83 & 13.54 & 14.81 \\\midrule
Ours& Mem.$\downarrow$ & \underline{0.60} & \underline{0.56} & \underline{0.62} & 1.11 & 1.26 & \textbf{0.40} & \underline{0.79} & \underline{0.76} \\
 (tile) & Param.$\downarrow$ & 47.85 & 45.51 & 48.16 & 85.14 & 95.75 & 24.29 & 61.28 & 58.28 \\\midrule
Ours  & Mem.$\downarrow$ & 1.08 & 1.18 & 1.06 & 1.36 & 1.44 & 0.89 & 1.17 & 1.17 \\
(slab)& Param.$\downarrow$ & 41.90 & 42.00 & 41.26 & 61.24 & 72.68 & 20.94 & 49.48 & 47.07 \\
\bottomrule
\end{tabular}
\begin{tablenotes}[flushleft]
\footnotesize
\item
\begin{minipage}[t]{\linewidth}
GVF leverages relatively more parameters while maintaining low GPU memory consumption.
\end{minipage}
\end{tablenotes}
\end{threeparttable}
}
\end{table}

\begin{figure}[t]
\setlength{\abovecaptionskip}{0pt} 
\setlength{\belowcaptionskip}{0pt} 
\centering\includegraphics[width=0.7\linewidth]{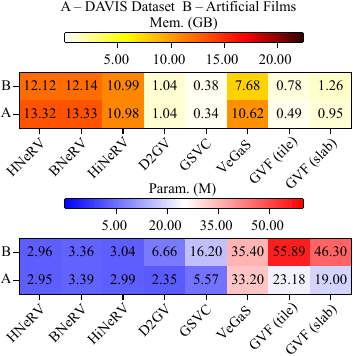}
\caption{Quantitative comparison of model complexity on the DAVIS dataset and the artificial films. The parameters of explicit representations are larger than those of implicit representations. The parameters of the slab-based GVF are smaller than those of the tile-based GVF. In terms of GPU memory consumption, both the tile-based and slab-based GVF consume about 1 GB.}
\label{fig:davis_custom_complexity}
\end{figure}

Fig.~\ref{fig:davis_custom_complexity} presents the heatmaps comparing model complexity on the DAVIS dataset and artificial films. In terms of memory usage, INR-based methods require more than 10 GB of memory, whereas GVF generally needs only about 1 GB. Specifically, the tile-based GVF requires merely 0.49 GB on the DAVIS dataset. Compared with the tile-based GVF, the slab-based GVF consumes an additional 0.46 GB and 0.48 GB when trained on the DAVIS dataset and artificial films, respectively. Regarding parameters, GVF maintains a relatively large number of parameters in the Gaussian video field. Relative to the tile-based GVF, the slab-based GVF contains 4.18 M and 9.59 M fewer parameters on the DAVIS dataset and artificial films, respectively.

\subsubsection{Discussions}
The INR-based methods compress parameters by embedding them into high-dimensional implicit features, resulting in a relatively low model complexity. However, since all parameters are involved in training, these approaches suffer from high GPU memory consumption. In contrast, GVF maintains low memory usage because only neighboring Gaussians contribute to the training frames, and the sliding-chunk strategy ensures that only a small subset of Gaussians remains active during training. Nevertheless, as a fully explicit representation without embeddings, GVF faces the same storage problem as 3DGS. Fortunately, model compression techniques such as parameter quantization \cite{ren2025octree, chen2025hac++} and Level of Detail (LOD) \cite{di2026gode}, which have demonstrated remarkable compression performance in the original 3DGS by achieving up to $100\times$ compression with negligible rendering degradation, are equally applicable to GVF. Detailed techniques can be found in the survey \cite{bagdasarian20253dgs}. Therefore, GVF also holds considerable promise for efficient video compression and storage.

\subsection{Super-Resolution and Low-Resolution Rendering}
\begin{figure}[t]
\setlength{\abovecaptionskip}{0pt} 
\setlength{\belowcaptionskip}{0pt} 
\centering\includegraphics[width=0.85\linewidth]{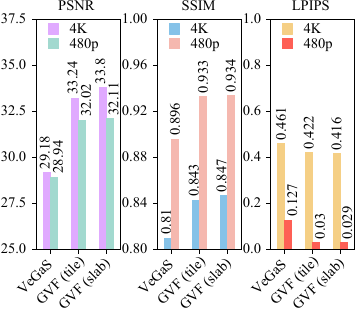}
\caption{Quantitative results of rendering quality at different resolutions on the UVG and DAVIS datasets. GVF consistently achieves superior performance across diverse resolutions and is not limited to the training resolution.}
\label{fig:super_resolution_rendering}
\end{figure}

The results of super-resolution rendering to 4K on the UVG dataset and low-resolution rendering to 480p on the DAVIS dataset using video models trained at 1080p are presented in Fig.~\ref{fig:super_resolution_rendering}. Compared with rendering at the training resolution, GVF exhibits a decline in quality at other resolutions but still outperforms competing methods. Relative to VeGaS, our tile-based GVF achieves PSNR improvements of 4.06 dB on UVG and 3.08 dB on DAVIS. The slab-based variant further improves PSNR by 0.56 dB and 0.09 dB over the tile-based GVF on UVG and DAVIS, respectively.

\begin{figure}[t]
\setlength{\abovecaptionskip}{0pt} 
\setlength{\belowcaptionskip}{0pt} 
\centering\includegraphics[width=0.95\linewidth]{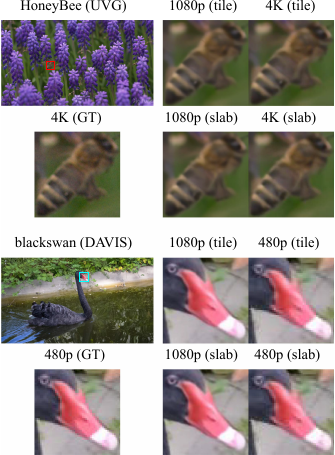}
\caption{Visualization of super-resolution rendering on the UVG dataset and low-resolution rendering on the DAVIS dataset using the XYT 3D Gaussian field trained at 1080p. The reconstructed Gaussian videos support rendering at arbitrary resolutions.}
\label{fig:super_resolution_vis}
\end{figure}

Fig.~\ref{fig:super_resolution_vis} shows super-resolution and low-resolution rendering visualization results on the UVG and DAVIS datasets. For the \texttt{HoneyBee} video, the 4K rendering produces more coherent edges than the 1080p result, with jagged edges smoothed by interpolation and fewer noise patterns compared with the 4K ground truth. In the \texttt{blackswan} video, the low-resolution rendering preserves the main details and demonstrates reasonable sampling. Notably, GVF supports rendering at arbitrary resolutions without constraints on video aspect ratios, enabling playback across diverse streaming devices such as computers and mobile phones.

\subsection{Ablation Study}
To validate the effectiveness of the parameters and components of GVF, we conduct extensive ablation studies on the UVG dataset.

\subsubsection{Sliding Chunk Training Strategy}
\begin{figure}[t]
\setlength{\abovecaptionskip}{0pt} 
\setlength{\belowcaptionskip}{0pt} 
\centering\includegraphics[width=0.95\linewidth]{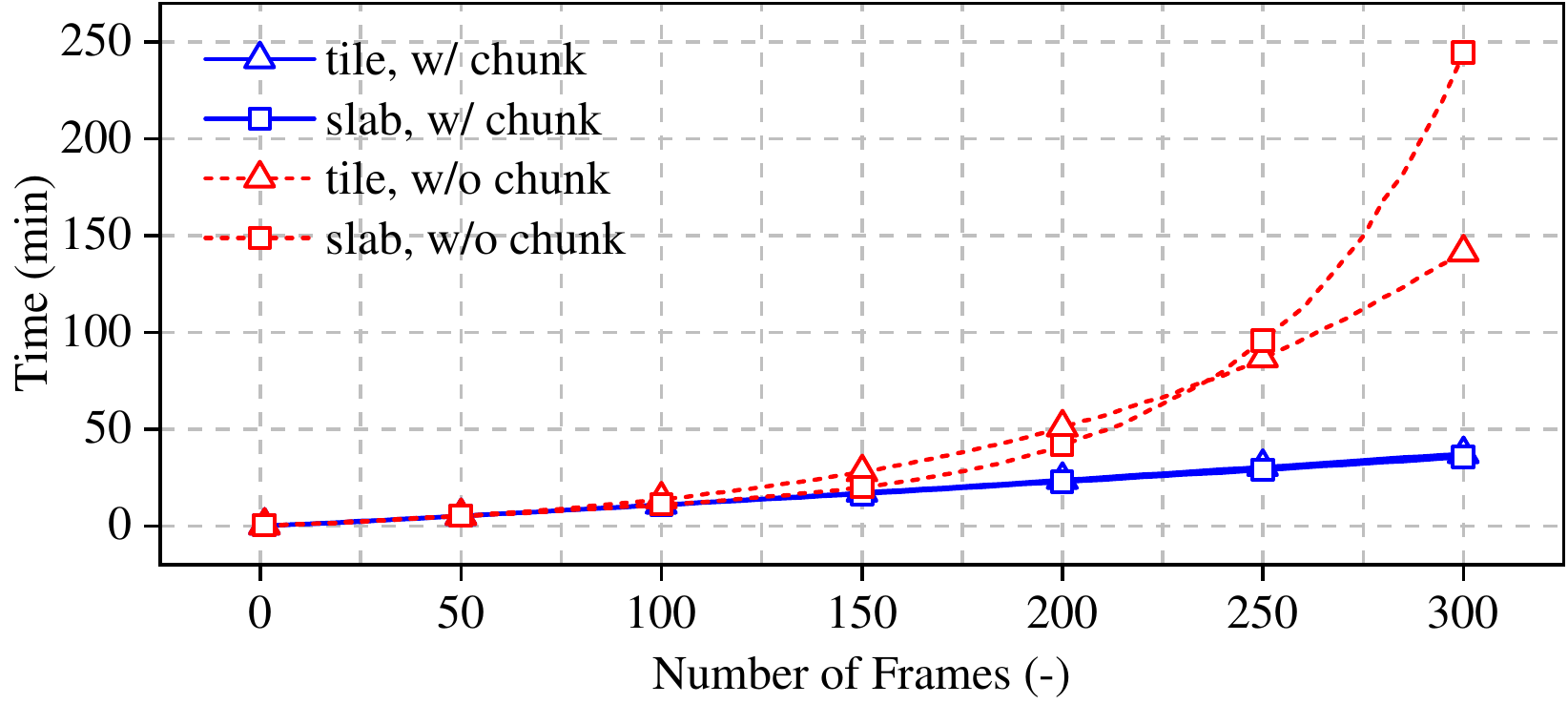}
\caption{Effect of the sliding-chunk training strategy on training time with increasing video length in the UVG/\texttt{ShakeNDry} sequence. By adopting the sliding-chunk training strategy, the training process can be significantly accelerated for long-video reconstruction.}
\label{fig:sliding_chunk_time}
\end{figure}

We evaluated the training time of GVF with and without the sliding-chunk strategy under increasing video lengths, as shown in Fig.~\ref{fig:sliding_chunk_time}. Without the sliding-chunk strategy, the training time of both tile-based and slab-based GVF exhibits nonlinear growth as the video length increases. In contrast, with the sliding-chunk strategy, the training time increases linearly. When training on 300 frames, the training time of tile-based and slab-based Gaussian fields with the sliding-chunk strategy is only $0.26 \times$ and $0.15 \times$ of that without it. Moreover, this strategy inherently enables distributed or multi-GPU training, highlighting the substantial potential of GVF for modeling long videos.

\subsubsection{Chunk-Split Model vs. Unified Model}
As shown in Tab.~\ref{tab:ablation_chunk_model}, we compared the rendering performance and speed between the chunk-split model (with chunk) and the unified model (without chunk) for video representation. The unified model yields substantially lower rendering fidelity and frame-rate efficiency than the chunk-split model. Specifically, the PSNR of the unified model is reduced by 3.82 dB and 5.81 dB compared to the tile-based and slab-based GVF, respectively, while the FPS drops to only $0.22 \times$ and $0.10 \times$, respectively. This degradation is primarily due to the elongation of the 3D Gaussians along the temporal dimension in the unified model, which not only introduces rendering noise but also increases the number of coherent Gaussians.

\begin{table}[t]
\setlength{\abovecaptionskip}{0pt} 
\setlength{\belowcaptionskip}{0pt} 
\centering
\tabcolsep=4pt
\caption{Evaluation of rendering performance and efficiency between the chunk-split model (w/ chunk) and the unified model (w/o chunk) on the UVG/\texttt{ShakeNDry} sequence.}
\label{tab:ablation_chunk_model}
{
\begin{threeparttable}
\begin{tabular}{ccccc}
\toprule
\multirow{2}{*}{\raisebox{-0.5\height}{Method}} & \multicolumn{2}{c}{GVF (tile)} & \multicolumn{2}{c}{GVF (slab)} \\
\cmidrule(lr){2-3} \cmidrule(lr){4-5}
 & w/ chunk & w/o chunk & w/ chunk & w/o chunk \\
\midrule
PSNR$\uparrow$ & \textbf{35.32} & 31.50 & \textbf{36.16} & 30.35 \\
FPS$\uparrow$ & \textbf{681.07} & 147.41 & \textbf{853.36} & 82.96 \\
\bottomrule
\end{tabular}
\begin{tablenotes}[flushleft]
\footnotesize
\item
\begin{minipage}[t]{\linewidth}
The chunk-split model demonstrates enhanced rendering fidelity while significantly improving rendering speed.
\end{minipage}
\end{tablenotes}
\end{threeparttable}
}
\end{table}

\subsubsection{Densification Threshold}
\begin{figure}[t]
\setlength{\abovecaptionskip}{0pt} 
\setlength{\belowcaptionskip}{0pt} 
\centering\includegraphics[width=0.95\linewidth]{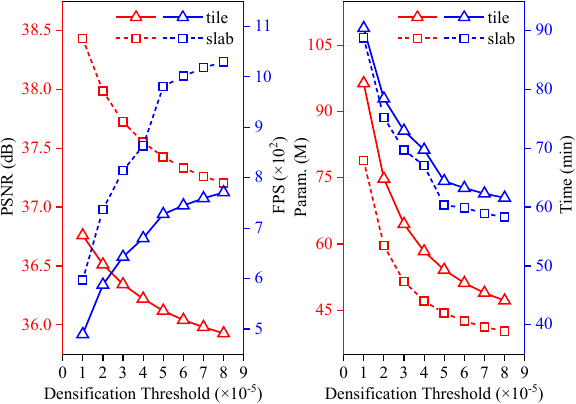}
\caption{Effect of the densification threshold on rendering performance, speed, parameter count, and training time. The threshold influences rendering performance, efficiency, and model complexity through the density of the densified Gaussians.}
\label{fig:densification_threshold}
\end{figure}

The effect of the densification threshold is illustrated in Fig.~\ref{fig:densification_threshold}. As the threshold decreases, both the tile-based and slab-based GVF exhibit increases in PSNR, parameter count, and training time, while the rendering speed gradually declines. When the threshold is reduced from $8 \times 10^{-5}$ to $1 \times 10^{-5}$, the slab-based GVF delivers increases of 1.23 dB in PSNR, 38.36 M in parameters, and 30.48 min in training time, accompanied by an FPS reduction of 423.73. The determination of the threshold involves a trade-off among rendering fidelity, computational efficiency, and model complexity.

\subsubsection{$\mathcal{C}^{exp}$ vs. $\mathcal{C}^{acc}$}
As shown in Tab.~\ref{tab:ablation_blending}, we compare two color blending methods: expected color $\mathcal{C}^{exp}$ and accumulated color $\mathcal{C}^{acc}$ (used in \cite{zhang2024gaussianimage}). Both the tile-based and slab-based variants show inferior rendering quality when adopting accumulated color compared with expected color. For slab-based GVF, even with $3.29\times$ more Gaussians, the PSNR under accumulated color remains 1.61 dB lower than that achieved with expected color. This indicates that the weighted $\alpha$-blending of the expected color more effectively represents both low-frequency and high-frequency features of videos.

\begin{table}[t]
\setlength{\abovecaptionskip}{0pt} 
\setlength{\belowcaptionskip}{0pt} 
\centering\tabcolsep=4pt
\caption{Effect of different $\alpha$-blending methods on color rendering performance and parameters in the UVG dataset.}
\label{tab:ablation_blending}
{
\begin{threeparttable}
\begin{tabular}{ccccc}
\toprule
\multirow{2}{*}{\raisebox{-0.5\height}{Method}} & \multicolumn{2}{c}{GVF (tile)} & \multicolumn{2}{c}{GVF (slab)} \\
\cmidrule(lr){2-3} \cmidrule(lr){4-5}
 & w/ $\mathcal{C}^{exp}$ & w/ $\mathcal{C}^{acc}$ & w/ $\mathcal{C}^{exp}$ & w/ $\mathcal{C}^{acc}$ \\
\midrule
PSNR$\uparrow$ & \textbf{36.22} & 31.12 & \textbf{37.55} & 35.94 \\
Param.$\downarrow$ & \textbf{58.28} & 178.21 & \textbf{47.06} & 154.78 \\
\bottomrule
\end{tabular}
\begin{tablenotes}[flushleft]
\footnotesize
\item
\begin{minipage}[t]{\linewidth}
Using the expected color $\mathcal{C}^{exp}$ enables better rendering performance with fewer Gaussians.
\end{minipage}
\end{tablenotes}
\end{threeparttable}
}
\end{table}

\section{Conclusions and Future Work}
In this paper, we propose GVF, a novel paradigm for generic video representation using spatiotemporal 3D Gaussians. We introduce a tile-based temporally sliced rasterization process for video rendering in the XYT 3D Gaussian field and further propose a slab-based rasterization process that enables direct video synthesis in the 3D spatiotemporal domain. The forward propagation and backward gradients of both renderers are carefully derived and efficiently implemented in CUDA with Gaussian-tile and Gaussian-slab intersection algorithms. For enhanced efficiency and high fidelity, we propose a sliding-chunk training strategy and a spatiotemporal Gaussian densification strategy. Compared with the baselines, our tile-based and slab-based GVF achieve PSNR improvements of 1.03 dB and 2.36 dB on the UVG dataset, and 1.69 dB and 2.29 dB on the DAVIS dataset, respectively, while reaching rendering speeds of 600 FPS and 900 FPS with only about 1 GB of GPU memory usage during training. Extensive evaluations on artificial film synthesis and super-resolution demonstrate the impressive representational capacity, generality, and versatility of GVF for real-time high-fidelity video synthesis.

The primary limitation of current GVF lies in the intolerable parameter scale of millions of 3D Gaussians, which hinders the efficient storage. As future work, we plan to apply advanced compression techniques to achieve compact video field. Moreover, integrating segmentation, semantics, audio, and language embeddings into the XYT 3D Gaussian video field, as well as extending the framework to long-duration films, represents an attractive and important direction.

\bibliographystyle{IEEEtran}
\bibliography{references}

\begin{IEEEbiography}[{\includegraphics[width=1in,height=1.25in,clip,keepaspectratio]{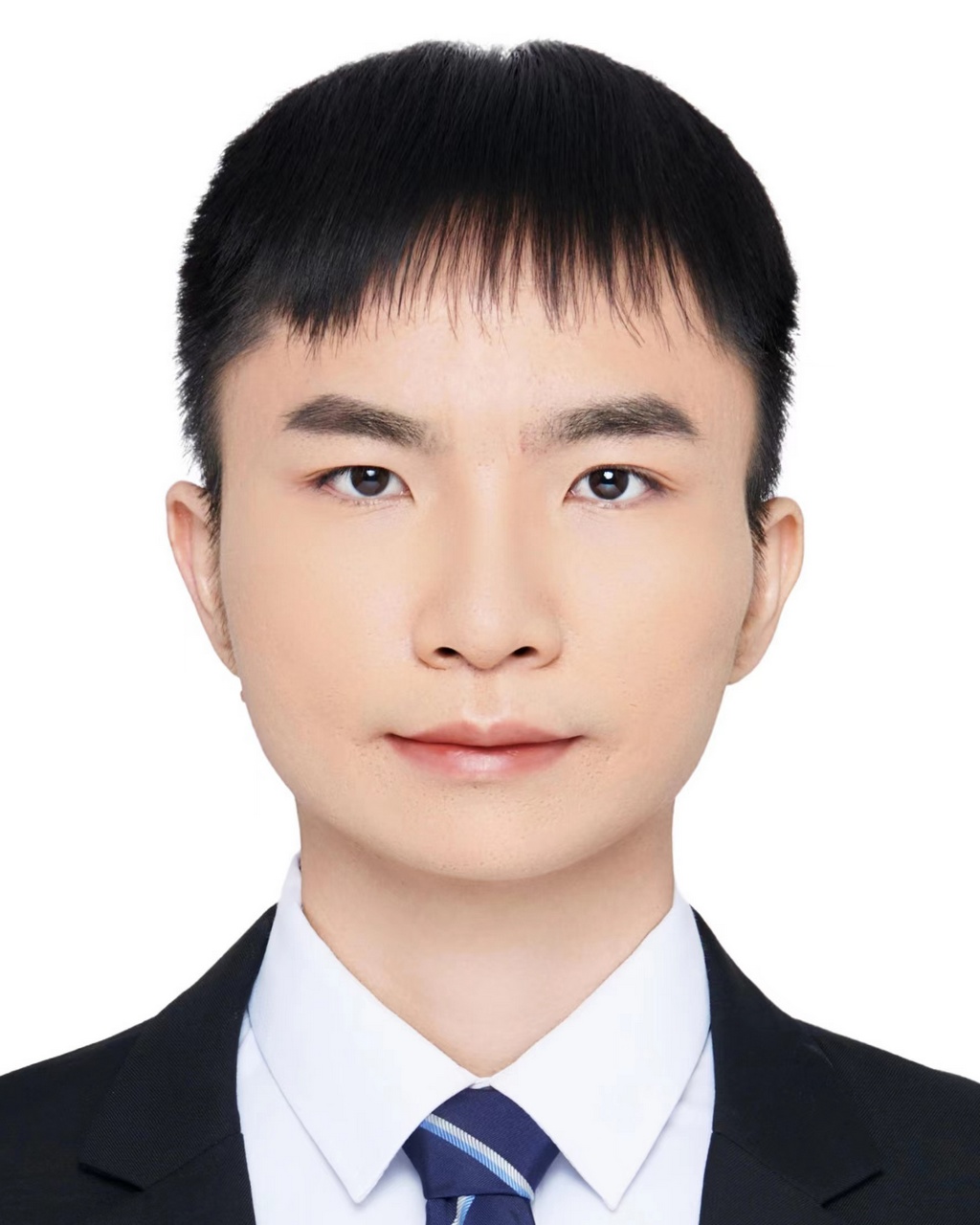}}]{Xuyang Tang} (Graduate Student Member, IEEE) received the bachelor's degree in energy and power engineering from Shandong University, Jinan, China, in 2019, and the master's degree in power engineering and engineering thermophysics from Shanghai Jiao Tong University, Shanghai, China, in 2022. He is currently pursuing the Ph.D. degree in mechanical engineering at The Hong Kong Polytechnic University, Hong Kong.

His research interests include 3D Gaussian splatting, simultaneous localization and mapping, spatial intelligence, and world models.
\end{IEEEbiography}

\begin{IEEEbiography}[{\includegraphics[width=1in,height=1.25in,clip,keepaspectratio]{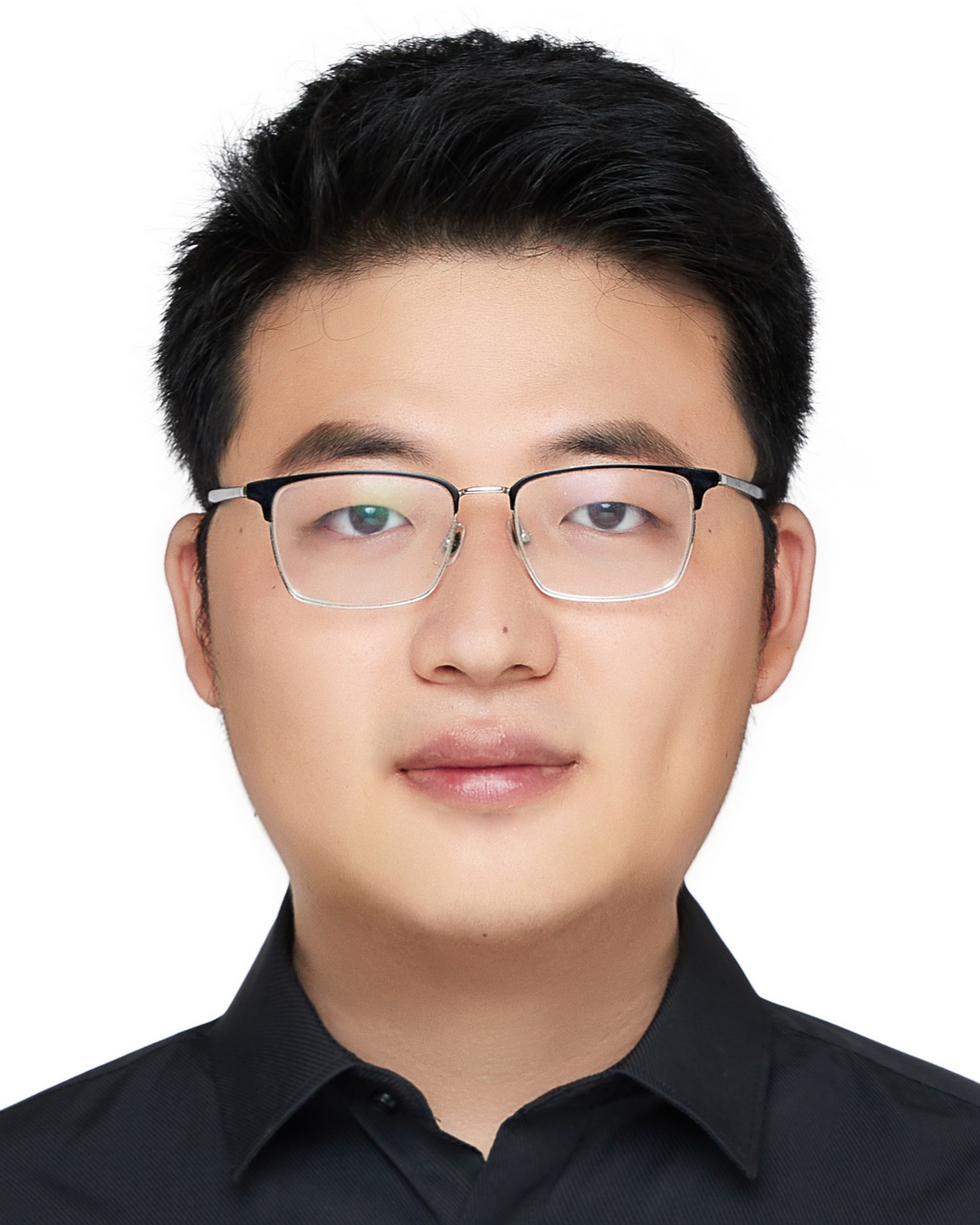}}]{Keyu Chen} received the B.Eng. degree in aerospace engineering from Northwestern Polytechnical University, Xi’an, China, the M.Eng. degree in aeronautical and astronautical science and technology from the Harbin Institute of Technology, Harbin, China, and the Ph.D. degree in mechanical engineering from The Hong Kong Polytechnic University, Hong Kong, in 2019, 2021, and 2026, respectively.

His research interests include robotic navigation, trajectory estimation, simultaneous localization and mapping, spatial perception, and 3D reconstruction.
\end{IEEEbiography}

\begin{IEEEbiography}[{\includegraphics[width=1in,height=1.25in,clip,keepaspectratio]{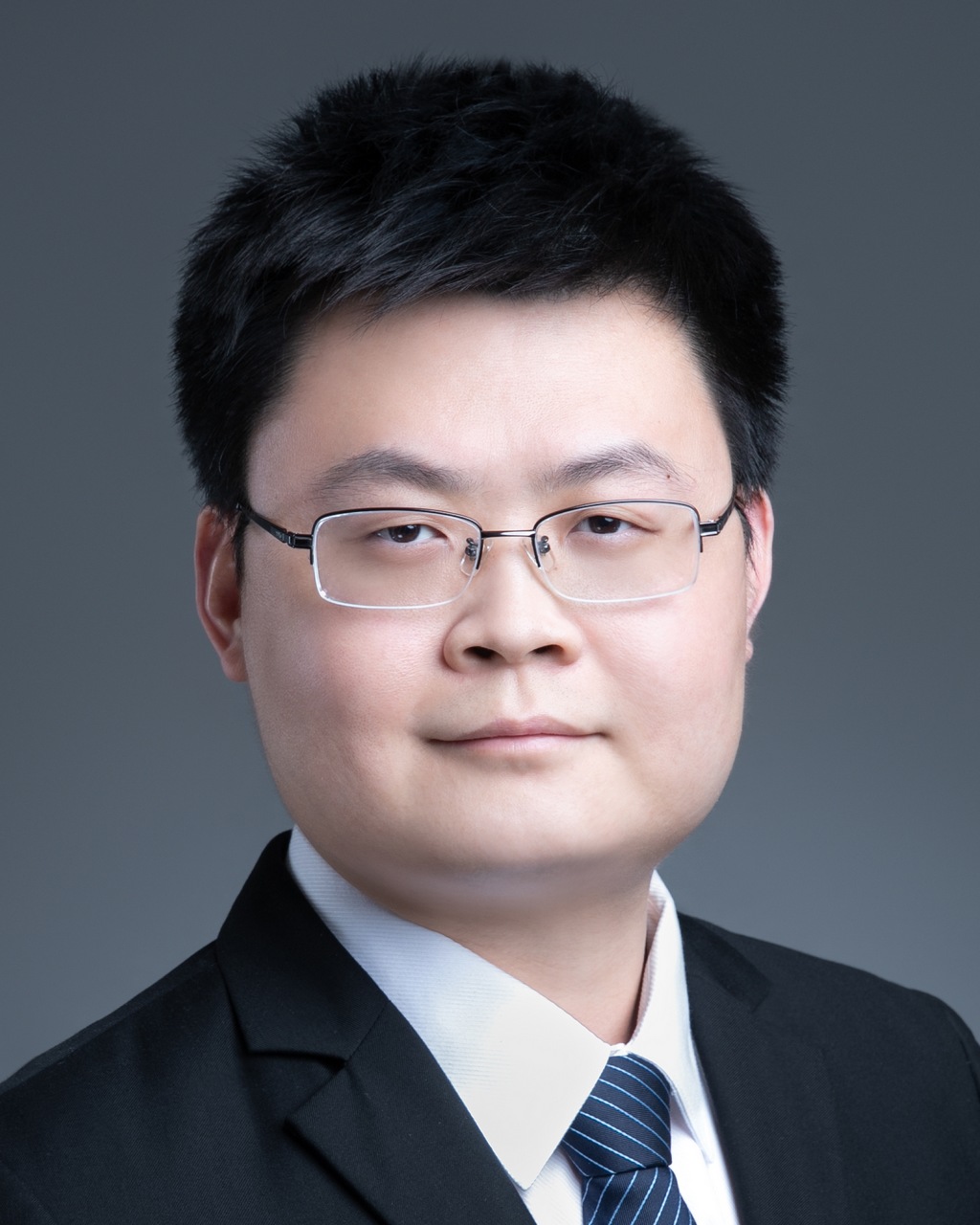}}]{Yuxiang Sun} (Senior Member, IEEE) received the Ph.D. degree in electronic engineering from The Chinese University of Hong Kong, Shatin, New Territories, Hong Kong, in 2017. 

He is currently an Assistant Professor with the Department of Mechanical Engineering, City University of Hong Kong, Kowloon, Hong Kong. His research interests include robotics and embodied AI, robot learning, robotic perception and control, quadruped and humanoid robots, autonomous navigation, mobile manipulation, loco-manipulation, spatial intelligence, simultaneous localization and mapping, etc.

Prof. Sun is currently an Associate Editor for several journals, including IEEE Transactions on Intelligent Transportation Systems, IEEE Transactions on Automation Science and Engineering, IEEE Transactions on Intelligent Vehicles, and IEEE Robotics and Automation Letters. He has also served as an Associate Editor for conferences, including IEEE International Conference on Robotics and Automation and IEEE/RSJ International Conference on Intelligent Robots and Systems.

\end{IEEEbiography}

\end{document}